# Model underspecification contributes considerable uncertainty to explainable AI attributions of western U.S. water scarcity

**Authors:**

Yifan Luo[1*], Danielle S. Grogan[2], Shan Zuidema[2], Richard B. Lammers[2], Jiameng Zheng[3], Matthew D. Lisk[4], Karen Fisher-Vanden[5], Sheila M. Olmstead[6] and Vivek Srikrishnan[7]

[1]School of Civil and Environmental Engineering, Cornell University, Ithaca, NY

[2]Earth Systems Research Center, Institute for the Study of Earth, Oceans, and Space, University of New Hampshire, Durham, NH

[3]Department of Agricultural Economics and Agribusiness, Louisiana State University, Baton Rouge, LA

[4]Earth and Environmental Systems Institute, Pennsylvania State University, University Park, PA

[5]School of Sustainability, Arizona State University, Tempe, AZ

[6]Brooks School of Public Policy, Cornell University, Ithaca, NY

[7]Department of Biological and Environmental Engineering, Cornell University, Ithaca, NY

## Abstract

Water scarcity is a hydrologic problem with complex dynamics and governance challenges. Explainable AI (XAI) is increasingly used to explain machine learning (ML) models, which help address the complexity of hydrologic systems. One often-hidden source of XAI uncertainty is model underspecification, where the data cannot constrain the relationship an ML model learns between inputs and outputs. Here we examine the influence of underspecification on XAI attributions using an ensemble of five emulators, each trained with a different random seed, of a hydrologic model’s simulated unmet water demand. Changing emulators shifts 15-19% of XAI importance between inputs, versus 19% from changing the method and 24% from changing baselines. Emulators also disagree on top drivers of water scarcity in a third of comparisons. Disagreements occur even when two emulators’ predictions agree closely. This suggests that XAI should not be used to inform water management without underspecification checks.

## Introduction

Water scarcity, defined as a mismatch between freshwater demand and available supply, is a persistent challenge across the western United States. The region’s water management, shaped by 20th-century reservoir development and water rights allocations[1], is increasingly under stress from intensifying aridity, groundwater depletion, and complex governance constraints[2–4]. Attributing water scarcity to its underlying drivers is essential for water planning, drought response, and long-term adaptation[5,6]. Quantifying the relative contributions of physical supply variability versus socially-mediated demand fluctuations is difficult because hydrologic systems are nonlinear, spatially and temporally connected, and shaped by interactions between physical processes, socioeconomic demands, and institutions[4,7]. Tracing shortages to their origins requires representations of these processes at water-governance relevant scales.

While process-based models (PBMs) can be used to simulate and analyze water scarcity under a variety of physical and socioeconomic conditions, these models can be computationally expensive, limiting the ability to conduct rigorous uncertainty and sensitivity analyses[8]. Machine learning (ML) models have been increasingly used in hydrology for emulation of PBMs or to increase skill at learning complex dynamics[9–11]. However, the improvement in statistical skill associated with certain classes of ML models comes at the expense of interpretability[12,13]. This is particularly important in water management, where decisions are high-stakes and often litigious, and where stakeholders are unlikely to accept operational or policy changes justified only by an opaque algorithm[14,15].

Explainable AI (XAI) methods attempt to address this challenge by attributing predictions to input drivers (or features, in ML terms), in principle facilitating sensitivity analyses and conceptual model checking for otherwise black-box models[16,17]. XAI methods have been used in a variety of hydrological analyses to identify drivers and diagnose process-based models[18–22]. However, there are several sources of variability in XAI explanations which can influence the resulting attributions. Different XAI methods rely on different mathematical definitions of “importance” and therefore may produce different attributions for the same trained model[23–27], and XAI methods are known to be sensitive to the choice of baseline against which attributions are calculated[28] as well as correlated inputs[29].

One less visible source of XAI uncertainty is model uncertainty due to underspecification[30]. Complex ML models are high-variance statistical models and are subject to parameter uncertainty: different parameterizations may achieve similar performance scores while learning different input-output relationships. Model underspecification can materialize through variations in the same model architecture, trained to similar levels of skill, using different random seeds in training. The resulting equifinality[31,32] can produce distinguishable attributions across XAI methods[33–40].

While these sources of XAI uncertainty have been documented and identified, their potential impact on hydrologic analyses has not yet been evaluated and compared. Here, we analyze the limits of what XAI can tell us in complex settings where underspecification is possible, if not likely. We train five ML emulators of a water scarcity metric simulated by a macro-scale hydrologic PBM, the University of New Hampshire Water Balance Model (WBM)[41] (Extended Data Fig. 1a). WBM explicitly models natural hydrologic processes as well as human water use, infrastructure, and explicit flow routing through river networks. Our use of WBM as the source of our water scarcity target data is intended to facilitate this analysis by removing other complexities which accompany observed data, such as measurement errors and uncertainties about whether inputs are truly part of the data-generating process. However, we refer to WBM simulations and inputs moving forward as “observed” data to distinguish them from perturbed or averaged inputs for XAI computation.

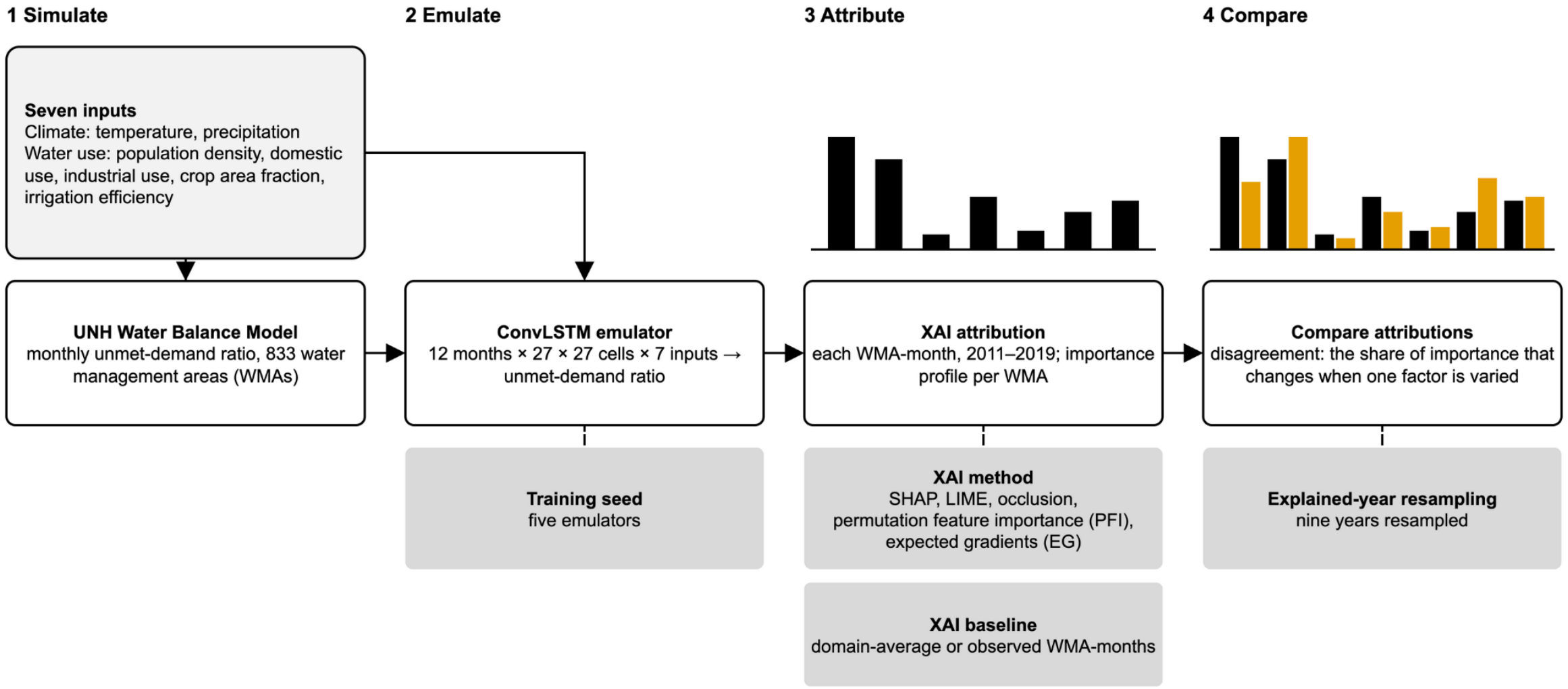

**Figure 1.** Study workflow. The UNH Water Balance Model (WBM) simulates monthly unmet demand. Five emulators are trained with different random seeds to emulate those simulations on a common data split (see Methods). Five XAI methods explain the fitted emulators, which are compared across different XAI methods, models, explained-year resampling, and XAI baseline sets (see Methods).

Our ML emulation framework uses Convolutional Long Short-Term Memory (ConvLSTM) networks, which captures both spatial patterns and temporal dependencies in gridded data[42] and have been successfully applied to hydrological emulation[43,44]. We then use several XAI methods (Extended Data Table 1) to analyze uncertainty from how each measures importance. This ensemble captures three broad families of XAI methods: coalition-based (SHAP[16]/LIME[45]), removal-based (occlusion[46]/Permutation Feature Importance (PFI)[39,47]), and gradient-based (Expected Gradients (EG)[48]/Integrated Gradients (IG)[49]). We use these methods with two plausible choices of baseline set, one which uses a sample of observed Water Management Area (WMA)-months and one which uses spatial domain-averaged values. Finally, we use 1,000 bootstrap resamples of the explained years used for attribution. The overall workflow is presented in Fig. 1. More details are provided in the Methods.

## Results

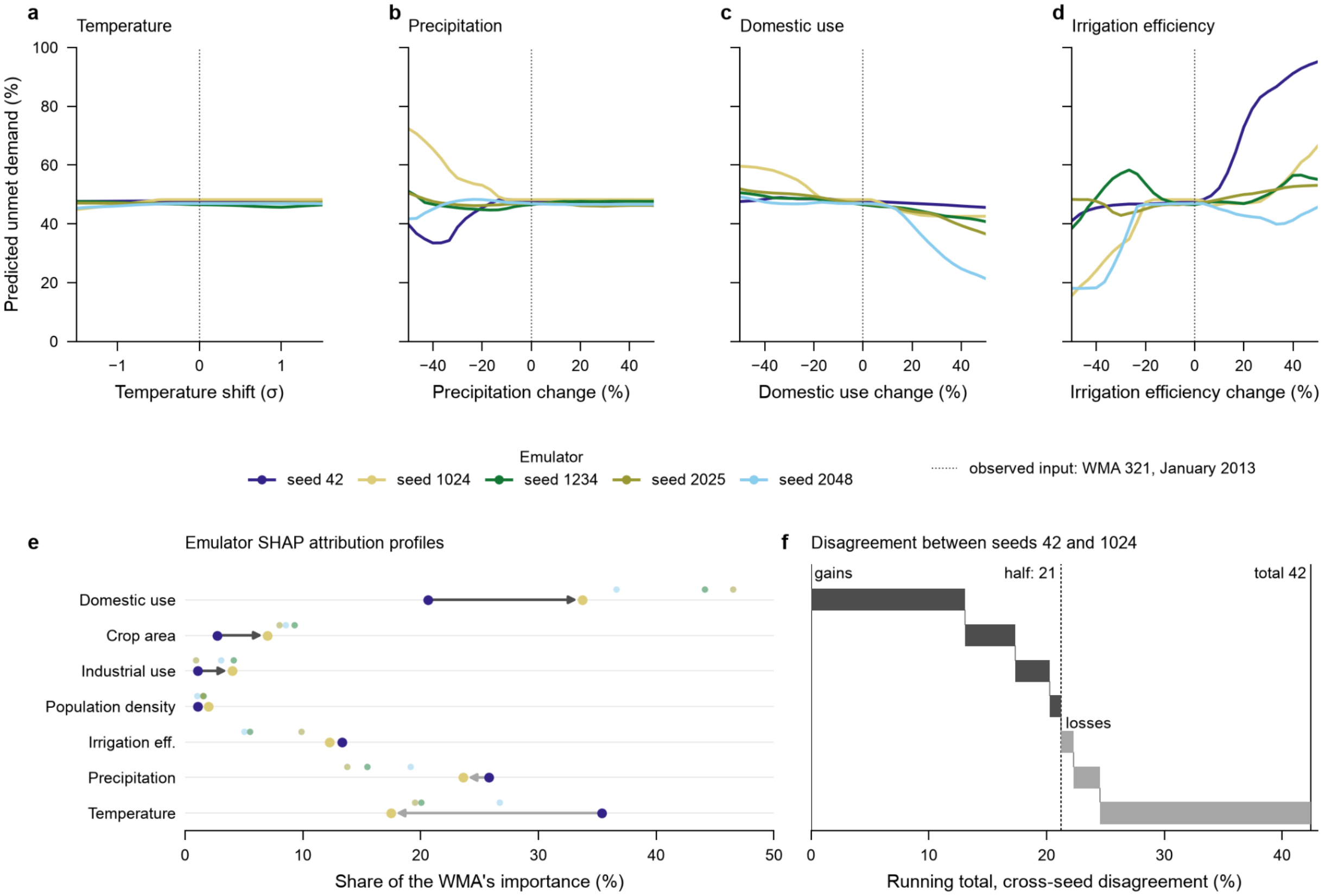

**Figure 2.** Model underspecification results in ML models trained with different seeds capturing different input-output relationships. (a-d) How the five emulators differ in their response to perturbations from an observed WMA-month in several inputs: (a) monthly average temperature (standard deviations in that WMA), (b) monthly average precipitation (% change), (c) domestic water use (% change), (d) irrigation efficiency fraction (% change). (e) Differences in SHAP attribution for this WMA; arrows show the difference between two candidate emulators, seeds 42 and 1024, with the other emulators’ attributions presented as faded dots. (f) How importance shifts, the amount of importance that has to be shifted between inputs to align two importance profiles, is calculated, illustrated using seeds 42 and 1024 for this WMA (see Methods for full details). Half of the total distance between inputs is the importance shift, in this case, 21%.

### *Underspecification results in importance attribution disagreement*

Each of our five emulators learned different mappings between the inputs and unmet demand despite achieving similar levels of testing and validation skill (Figure 2, Extended Data Table 2). Figure 2 shows an example of this underspecification for one WMA (WMA 321) and the resulting spread of SHAP attributions (as an example of this calculation). For the illustrated WMA-month (January 2013), the emulators all have the same response to temperature perturbations, but disagree on effects of reductions in precipitation, changes in domestic water use, and irrigation efficiency (Fig. 2a-d). These differences carry through to the SHAP importance profiles, which summarize all of the WMA's months: four emulators attribute the most importance to domestic water use, whereas seed 42 attributes the most to temperature. Aligning the profiles of seeds 42 and 1024 requires shifting 21% of the importance between inputs (Fig. 2e,f).

Regardless of method, it exceeds the level of cross-seed disagreement (the average importance shift across emulators) that would be expected based on resampling the data used for explanations by a factor of five-seven (Fig. 3a). This large effect is not the result of a few outlying WMAs: in 99–100% of WMAs the cross-seed disagreement exceeds the WMA's own resampling disagreement in at least 95% of bootstrap draws (Supplementary Fig. 1), and for SHAP and EG the middle 80% of WMAs lie between 10% and 26% (Fig. 3c,d). Moreover, where disagreement is largest depends on the method family: PFI concentrates it in fewer WMAs (36% below 10%, 7% at 30% or more; Fig. 3e). As a result, it is not always predictable how changing the definition of importance impacts which WMAs have greater disagreement.

Differences between the emulators change both the full importance profile (Fig. 3a, c-e) and which input is identified as the top driver (Fig. 3b, f-h). Identifying the top driver matters for water governance. If a WMA’s water scarcity is driven primarily by water-use, for example, demand-side measures such as efficiency improvements might be more effective than supply-side measures such as expanded storage or water purchases. As a result, emulators that disagree on the top driver could point to different preferred interventions. Our five emulators can disagree by up to 60% in a particular WMA across the full importance profile for removal-based methods and 40% for the others. There is little spatial pattern to where disagreements occur, nor are disagreements explained by the range of the inputs (Extended Data Fig. 1c-f).

This influences qualitative conclusions such as whether the top driver of water scarcity is driven by meteorological variability or water use. Applying XAI to the ensemble produces inconsistent assessments of the top driver in 28–37% of comparisons between two emulators for a given WMA (Fig. 4c), a bit less often for the coalition-based methods than the others (Extended Data Fig. 3b). No method results in all five emulators agreeing on the top driver in 50% of all WMAs, ranging from 48% for SHAP to 34% for occlusion and EG (Extended Data Fig. 4b,d; Supplementary Fig. 3d-f). These top driver change rates are also not limited to cases where one emulator assigns similar levels of importance to its top two drivers (Fig. 3b). The changes often flip the identified top driver from a meteorological input to a water-use input (64% for SHAP, 75% for EG, and 68% for PFI). This implies that underspecified XAI-based sensitivity analyses may not reliably inform interventions aimed at managing scarce water resources.

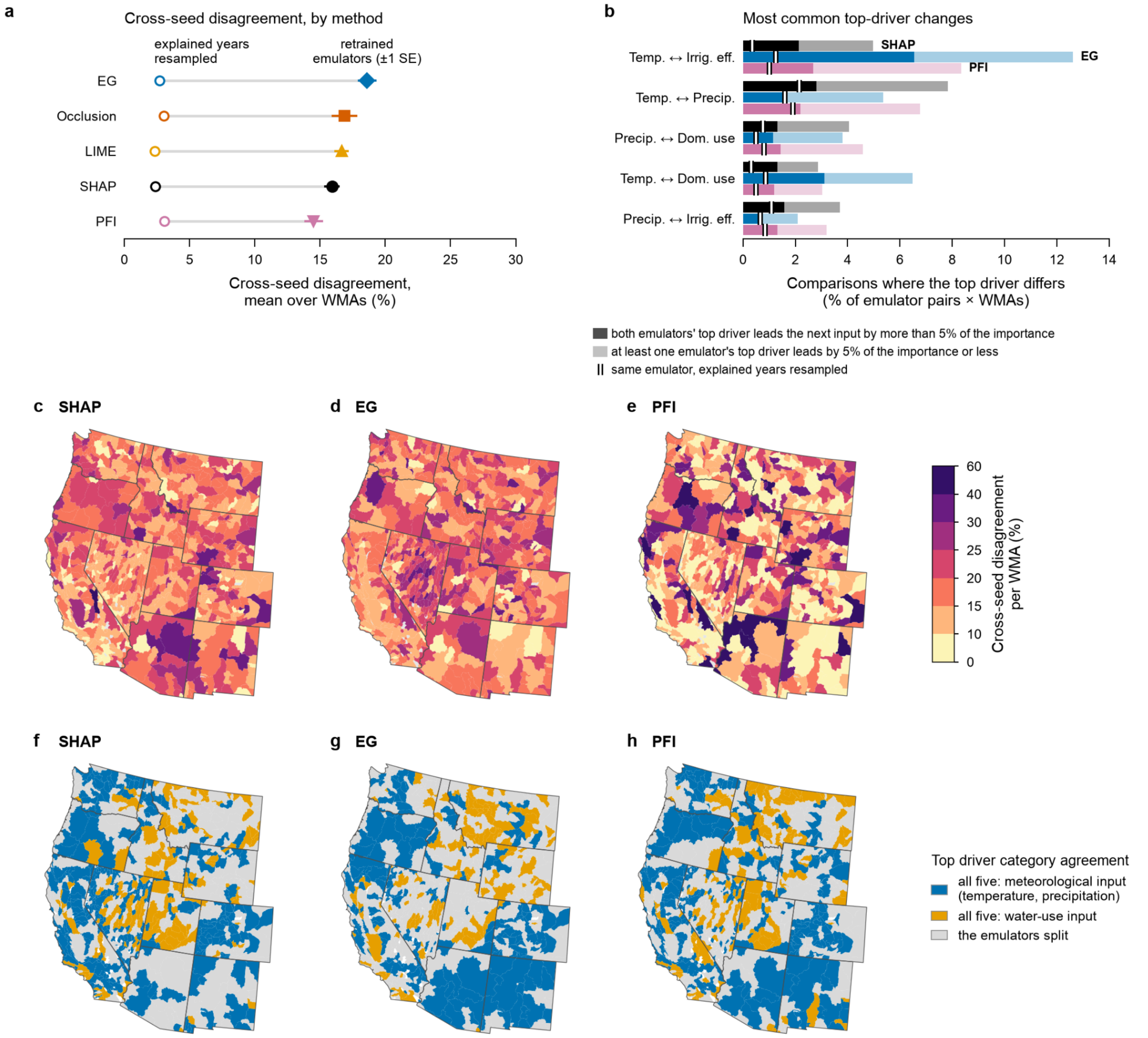

**Figure 3.** Differences in attributions across emulators. (a) Mean cross-seed disagreement per method (with one jackknife standard error) compared to the variability from re-evaluating attributions over time-blocked resampled explained years. (b) Most frequent top driver changes between emulator comparisons, coded by whether both emulators have more than a 5% importance gap between their top two drivers or if one has less of a gap; the frequency of flips for a single model with resampled evaluation years is the white line. (c-e) Per-WMA cross-seed disagreement for SHAP, EG, and PFI, chosen as representatives of their XAI method families. (f-h) Whether the emulator ensemble agreed on whether the top driver of unmet demand in that WMA was a meteorological input or a water-use input, or if they split, for SHAP, EG, and PFI.

### *Predictive agreement does not guarantee attribution agreement*

These importance and top-driver identification disagreements across emulators are effectively independent of whether the emulators agree on their unmet demand predictions (Fig. 4). For the same WMA-month, two emulators' predictions are within 1% in 63% of comparisons, yet their importance shifts are 20–27% (Fig. 4b). Similarly, for the 31% of comparisons with predictions between 1 and 10%, the importance shifts are between 18–26%. Importance shifts increase only for the 2% of comparisons whose predictions differ by more than about 18%. It is also high at the smallest gaps for occlusion and PFI (33–36% below 0.001%), almost all of which are months where both emulators predict less than 5% scarcity (Extended Data Fig. 2c-e). This highlights the role of underspecification (and the resulting equifinality): different emulators learn different combinations of inputs to obtain similar predictions of unmet demand, which directly influences the resulting attributions regardless of XAI method.

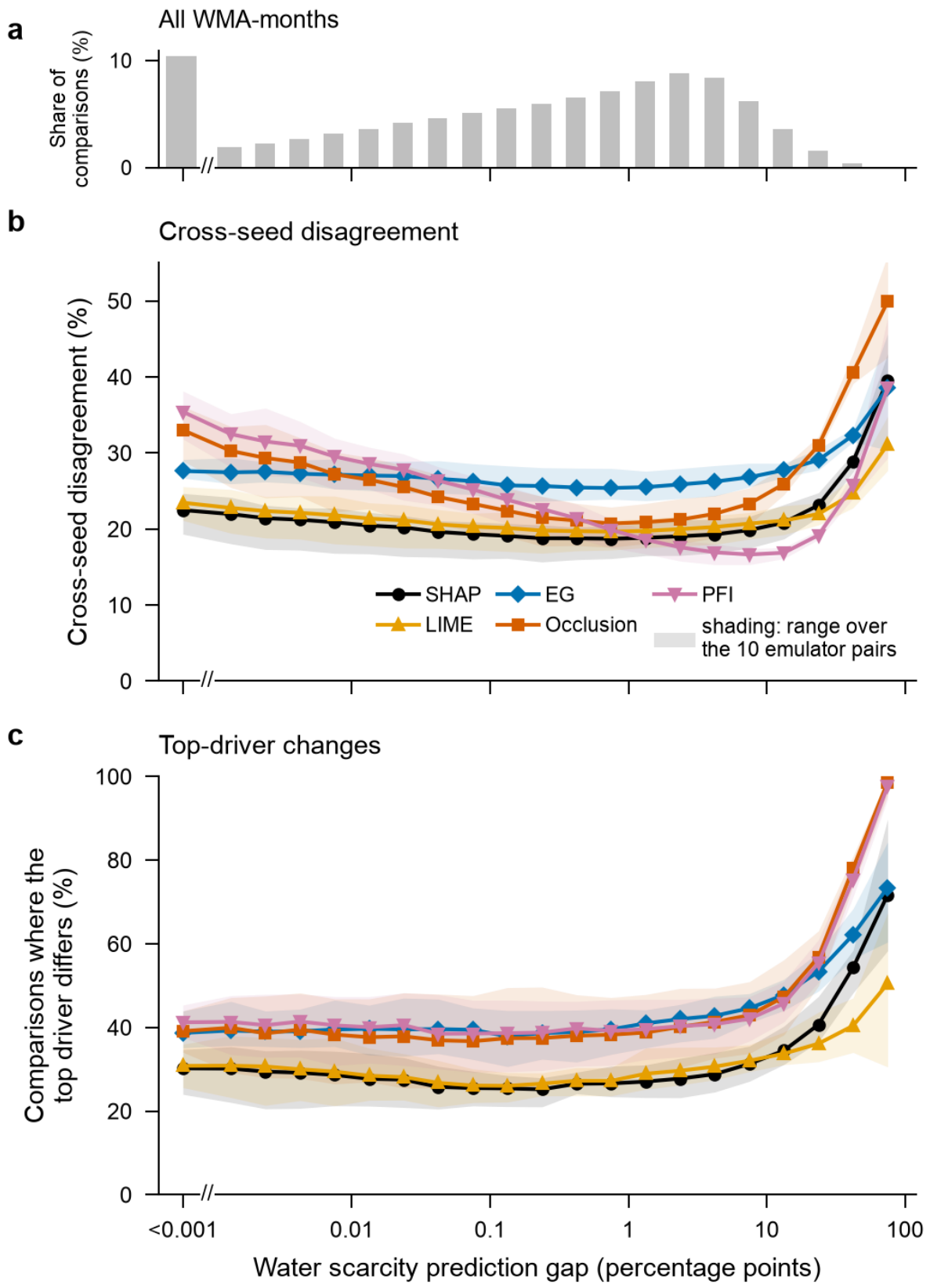

**Figure 4.** Prediction agreement vs importance shifts and top-driver change rates. (a) Distribution of unmet-demand prediction gaps between paired emulators for all WMA-months. (b) Importance shifts as a function of water-scarcity prediction gap by XAI method. The lines show the mean importance shifts for each method between emulators with the given prediction gap; the shaded regions are between the minimum and maximum importance shifts over all emulator comparisons. The same plot broken out by ranges of water-scarcity levels is shown in Extended Data Fig. 2c-e. (c) The same plot as (b) but for top driver change rates.

The same pattern holds for top-driver identifications (Fig. 4c); even the coalition-based methods, which tend to have fewer top-driver changes than the other method families, disagree in 25-32% of comparisons for prediction gaps up to 10%. The frequency at which this occurs is also independent of the predictive gap up from within 0.001 to 10%. One common heuristic might be to look at the attribution distance between the top driver and the next top driver and set a threshold to determine whether the top driver and the next are sufficiently close for the ranking to flip due to any particular source of uncertainty. However, this is not adequate to ensure robustness to underspecification — two emulators can disagree on their top-driver ranking even when both top drivers have more than 5% greater importance than the next input for their given model and XAI method (this occurs 10-15% of the time).

This occurs because XAI evaluation occurs outside of the inputs on which predictive skill was assessed. As shown in Fig. 2a-d and Extended Data Fig. 2a,b, all models can agree closely at the observed inputs but begin to vary dramatically once they are evaluated at perturbed combinations. Grouping correlated inputs does not help much: grouping temperature and precipitation, the most highly correlated input pair (Extended Data Fig. 5a) only reduces cross-seed SHAP disagreement from 16 +/- 1% to 15 +/- 1%, while grouping together three highly correlated pairs removes another 1%. Grouping the inputs into meteorological vs. water use still leaves 12 +/- 1% of cross-seed SHAP disagreement (Extended Data Fig. 6a).

### *Underspecification changes attributions nearly as much as method choice*

WMA-level attributions are most consistently sensitive to the choice of baseline set (average across methods: 24 +/- 1%), then XAI method (19 +/- <1%), then training seed (17 +/- 1%) (Fig. 5a, Supplementary Table 1). This is consistent with prior literature emphasizing careful baseline selection[28], though we note that our baseline changes are between two plausible but different baselines (an ensemble of observed WMA-months vs. domain-averaged months; Extended Data Fig. 7), and could be larger or smaller depending on how different two baseline choices are from each other. While the choice of emulator is the smallest of these three, it is larger than changing XAI methods within the same family. Moreover, this source of disagreement is often invisible as it requires multiple emulators to quantify.

The choice of seed also has strong interactions with both the baseline and method choice (Extended Data Fig. 3, Supplementary Table 1). Switching baseline sets shifts importance by a similar amount (21–26% on average over all WMAs), but in different directions: the change differs between two emulators by 23%, close to the 26% expected if their changes were unrelated (18% vs. 24% for switching methods). As a result, reliance on a single seed can show an unreliable sensitivity to a change in method or baseline choice in both direction and magnitude.

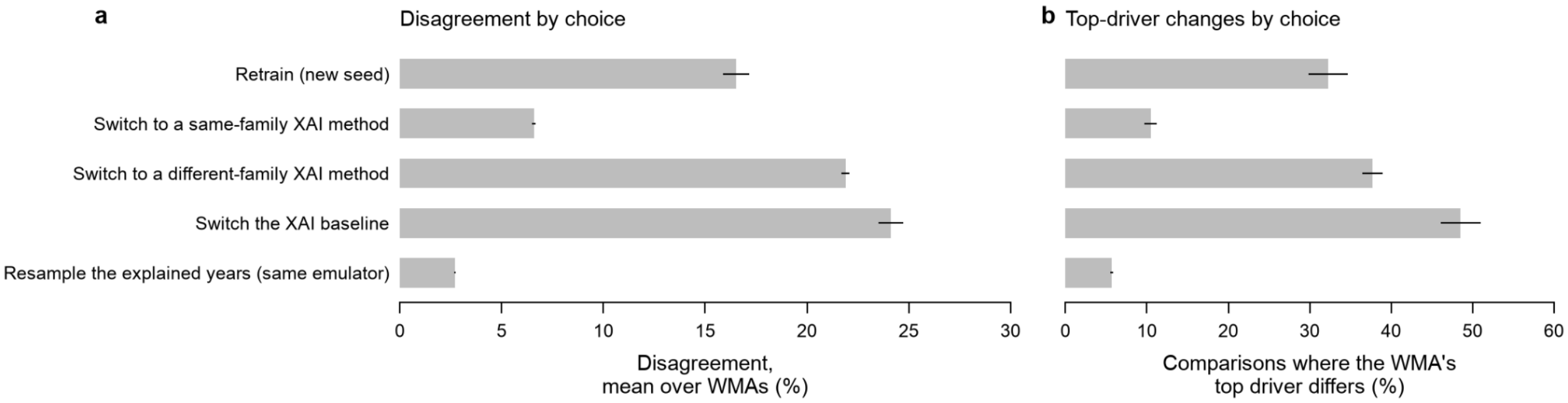

**Figure 5.** Importance shifts when the training seed, XAI method, baseline, or explained years change. Each row gives the disagreement, with whiskers showing +/- 1 leave-one-seed-out jackknife SE. (a) Mean of each WMA’s importance shift; (b) Change in identified top driver (across comparisons between pairs of emulators for each WMA). Grey bars are the means over methods or method pairs. Standard errors are provided in Supplementary Table 1, and expanded versions of this figure (with individual methods and models marked) are provided in Extended Data Fig. 3.

### *Emulators disagree in attributions of both main effects and interactions*

The disagreement between our emulators is largely in how importance is attributed to four inputs, regardless of XAI method (Fig. 6a): temperature (23–27% of importance shifts), irrigation efficiency (18–22%), precipitation (14–21%), and domestic water use (17–19%). These are also the inputs which are ranked the most important according to SHAP (Extended Data Fig. 5b). However, these inputs are not the most correlated with the simulated unmet demand: population density is the most highly correlated input (2% importance; $\rho=.20$ with unmet demand) but is ranked as the least important on average, with this low level of input importance consistent across emulators and methods (Extended Data Fig. 5b).

One potential explanation for the equifinality observed in Fig. 2 and the resulting attribution differences in Figs. 3 and 5 is that different XAI method families differ in how they attribute interactions between correlated inputs, and some do not at all. In principle, this could also explain the increased attribution of importance to inputs such as irrigation efficiency, which are only weakly correlated with the target output but which are more highly correlated with other inputs such as temperature and precipitation. We can detect this through pooling attributions, which would reduce disagreement if it stemmed from how importance is allocated between a given pair of inputs, suggesting that the other inputs’ importances are stable. However, pooling never removes more than 5% of disagreement (Extended Data Fig. 6b-f).

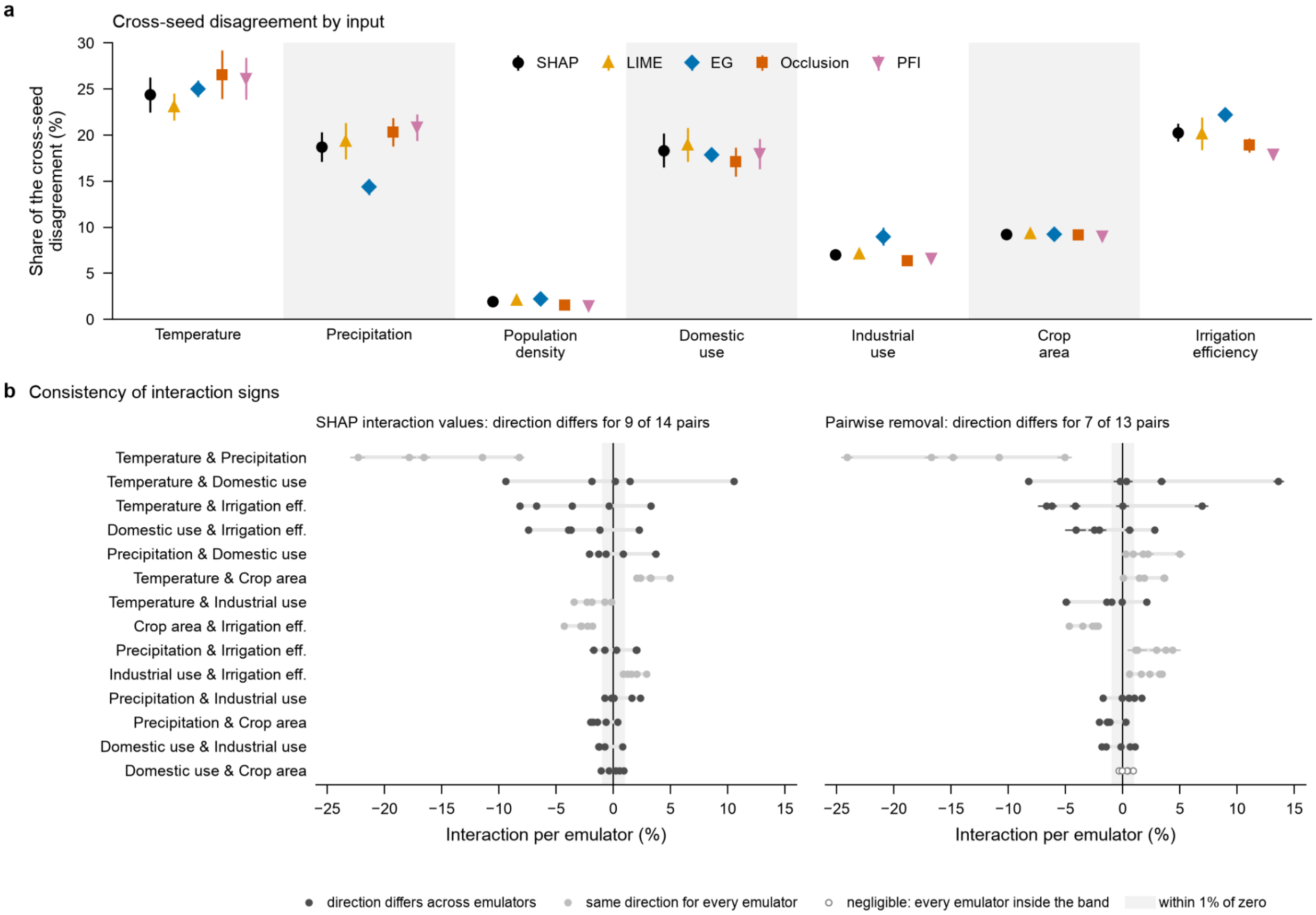

**Figure 6.** Input and interaction contributions to cross-seed disagreement. (a) Each input’s share of mean importance shifts for SHAP, LIME, EG, occlusion, and PFI across 833 WMAs and ten seed pairs. Whiskers show +/- 1 jackknife standard error and are not shown if they are smaller than the size of the marker (<=1%). (b) The strength of interactions between pairs of inputs from SHAP and pairwise removal (occlusion). Interactions are shown if their unsigned interaction strength for at least one emulator is greater than 1% and the 95% confidence interval excludes zero. Interactions are shown per emulator and colored black when the sign differs depending on which emulator is chosen and gray when the sign is consistent across emulators. All interactions are shown in Supplementary Fig. 5.

Perhaps most importantly, the signs of interactions are not stable across emulators. The extent to which importance shifts are due to differences in attributions of main effects vs. interactions varies depending on the method (Supplementary Table 2). However, regardless of the size of interactions, inconsistent signs compromise interpreting them as evidence of how different inputs combine to produce unmet demand. For example, nine of the fourteen pairs displayed in Fig. 6b shows unstable SHAP interaction signs, including those where individual emulators attribute a strong positive or negative interaction effect. As a result, depending on which seed an analyst happened to use to train their model, they might draw different conclusions about whether *e.g.* temperature and domestic water use amplified or diminished scarcity in combination. In some cases, these findings would be counterintuitive — one emulator shows a positive (synergistic) interaction between temperatures and irrigation efficiency, which might surprisingly suggest that these act in combination to increase unmet demand. This is one of our five emulators, but training and explaining multiple emulators was needed to see that. For interactions measured by pairwise removal, seven of thirteen non-negligible pairs have inconsistent interaction signs (Fig. 6b). Many of these individual emulators’ interaction confidence intervals (estimated from resampling evaluation years) exclude zero, which might be interpreted as a measure of statistically significant interaction sign, yet they disagree across different emulators.

## Discussion and Conclusion

XAI methods are increasingly used to find inputs which are most important for determining contentious and complex water resources outcomes. However, the attributions derived from these methods are subject to a large number of methodological choices, some of which are more visible than others. In this study, we compare the impact of the training seed, which directly influences the learned representation of ML models, to more visible choices such as the XAI method and the baseline set, in the context of understanding the drivers of water scarcity. The impact of training seed on the importance profile is relatively large and can further impact the assessment of sensitivity to XAI method and baseline choice. Moreover, this uncertainty is not merely the result of differences in how XAI methods measure interactions, but also comes from model underspecification — different ML models learn fundamentally different representations of the relationship inputs and the target (unmet demand in our case). Even when our models have similar predictions (within 1% of unmet demand) for a given WMA-month, the importance shifts are 20-27%, depending on the XAI method. This can confound not only the interpretation of interactions between inputs, but estimates of top drivers and relative importance.

The joint effect of these uncertainties mean that analyses involving XAI should be careful about identifying potential underspecification problems. Retraining models with a small number of different seeds, holding fixed the training/validation split, allows a comparison of the learned responses and attributions, which would reveal underspecification. This aligns with the recommendation from ref.[29] to train multiple models to assess the impact of correlated inputs. We summarize the challenges from underspecification and that might be faced in addressing its implications for XAI identified in this study in Table 1, and provide recommendations.

**Table 1:** Challenges posed by underspecification and suggestions for mitigating the potential for spurious XAI inferences.

| Challenge | Recommendation |
| --- | --- |
| Underspecification can be hidden when comparing models at observed inputs (Fig 2, Extended Data Fig. 2a,b) | Retrain models with several seeds and compare their response to perturbed inputs. When using a single seed without underspecification testing, clearly identify inferences as coming from a single model instance. |
| Predictive agreement can accompany substantial disagreement (Fig. 4b) | Do not take predictive agreement as evidence against underspecification |
| Top drivers change even where both lead the next input by more than 5%, and the majority of non-negligible interactions differ in sign across emulators (Figs. 3b, 6b) | Do not rely on a clear top driver, or on an interaction’s size, to judge robustness to underspecification |
| Disagreement between ensemble-averaged explanations declines at a relatively slow rate (extrapolated; Extended Data Fig. 8) | Averaging may be less efficient than reporting importance or top-driver uncertainty. |

Our analysis is subject to several limitations and caveats. First, we emulate a PBM, not observed data, and therefore inherit the biases and limitations of that PBM. As a result, we have tried not to overstate the substantive conclusions that our emulators and XAI analysis reveal, and focus instead on the limits of what XAI could tell us even in this idealized example. Second, we use a relatively small ensemble of five emulators, though it is more than is common in XAI practice. As a result, our ability to make recommendations about ensemble size is limited to the combinations we can produce from this emulator set. Moreover, while our estimate of our disagreement metric is unbiased (see Methods), we do not know if our set of seeds produced emulators with particularly high or low levels of disagreement. We present our results with standard errors, but any bias in the emulator sets will propagate to these estimates. We also fix the model architecture and hyperparameters as well as the training/validation split, but other changes are likely to add more disagreement, not decrease it.

Our analysis suggests that when XAI methods are used to obtain scientific insights, particularly for complex systems such as hydrology, reliable interpretation requires several lines of evidence and careful attention to model underspecification. In addition to comparing multiple XAI methods[23,50] and being careful about baseline set selection[28], either ensembles of models trained with different seeds should be used, or the results should be contextualized as stemming from a single emulator and attributions not presented as confident inferences. Additionally, comparisons of XAI attributions with domain knowledge where practical will be essential for potentially underspecified models, particularly in cases where the results reveal counterintuitive attributions — this could be an artifact of underspecification, rather than a meaningful insight, and could be misleading for contentious and societally critical problems like water scarcity.

# Data and Methods

## Study Area

This study focuses on 11 conterminous western U.S. states: Arizona, California, Colorado, Idaho, Montana, Nevada, New Mexico, Oregon, Utah, Washington, and Wyoming (Extended Data Fig. 1). This domain represents a large, interconnected region defined by shared hydrologic systems and administrative water management boundaries.

The primary spatial unit of analysis is the Water Management Area (WMA), which is an administrative boundary used by state agencies to allocate and manage water rights. This study uses WMA boundaries from the Harmonized Database of Western U.S. Water Rights (HarDWR)[51] v1.01, with 899 source WMA polygons across the 11-state domain. After intersecting the WMA rasterization, gridded predictors, and available WBM output files, 833 WMAs are retained in the processed input table used for emulator input. Our use of WMAs aligns the analysis with governance structures and captures spatial heterogeneity in water allocation.

We analyze the time period from 2010 to 2019 at monthly resolution, chosen to reflect recent hydrometeorological conditions and align with the availability of harmonized datasets for water rights and sectoral water use. This decade coincides with the western U.S. megadrought[2] and aligns with the temporal horizon of HarDWR[51]. The ten-year window provides sufficient months to capture seasonal variability within years while remaining computationally tractable, though a longer record would better capture interannual variability and low-frequency hydroclimatic modes.

## UNH Water Balance Model (WBM)

To generate scarcity simulations, we use the University of New Hampshire Water Balance Model (WBM), a gridded, process-based hydrologic model that simulates major components of the terrestrial water cycle and explicitly represents human water use and infrastructure[41]. WBM integrates meteorological forcing with land characteristics and explicitly represents human water use (domestic, industrial, agricultural) and infrastructure (impervious area, dams/reservoirs, canals, inter-basin transfers). It tracks sectoral withdrawals and allocations via a prior-appropriation water-rights module that distinguishes “wet” (physically available) from “paper” (allocated but unavailable) rights. Our WBM simulations cover the period from 2010–2019 at monthly resolution.

## Data Sources and Processing

The potential explanation inputs (features) for our ML model are a combination of meteorological and socioeconomic inputs. All predictors are harmonized to a common monthly spatial grid at approximately 0.1° spatial resolution prior to rasterization and input extraction.

The meteorological inputs are monthly 2-m air temperature (K) and precipitation (m/hr) from ERA5-derived monthly fields from 2010–2019[52]. These meteorological drivers are longitude-aligned, matched to the WMA raster grid, and averaged over each WMA.

We use population density (people/$km^2$) from the UNWPP-adjusted Gridded Population of the World (GPW) v4 for 2015[53]. Domestic and industrial water-use intensities ($m^3$/person/year) are derived from the USGS National Water Information System (NWIS) for 2016[54]. Crop area fraction (% area) is based on the Land-Use Harmonization 2 (LUH2) dataset for 2000[55], integrated with USDA Cropland Data Layer (CDL)[56]. Irrigation efficiency (%) is calibrated within WBM to match USGS 2010 observations[57]. These static variables are resampled to the target grid at 0.1° × 0.1° resolution without temporal variation. Because these socioeconomic predictors are taken from single baseline years (which is consistent with their use in the underlying WBM simulations), they do not resolve interannual changes in water use, land use, or management over 2010-2019.

The target variable consists of the unmet water demand ratio for each WMA and month, calculated from WBM outputs. At daily time steps, WBM simulates sectoral demands for irrigation, livestock, domestic, industrial, and fishery end uses, and allocates available surface and groundwater under an explicit water-rights framework. Formally, the unmet demand U for WMA i in day t is:

$$U_{i,t} = \frac{D_{i,t} - S_{i,t}}{D_{i,t}}$$

where $D_{i,t}$ is total water demand and $S_{i,t}$ is allocated supply aggregated over all sectors (irrigation, domestic, industrial, livestock, and fishery) for that WMA and month. $U_{i,t}=0$ indicates fully met demand and $U_{i,t}=1$ indicates complete unmet demand. We then calculate the monthly mean of this daily unmet ratio for each WMA.

## Deep Learning Emulator Development

We emulate WBM’s spatiotemporal dynamics with a Convolutional Long Short-Term Memory (ConvLSTM) network[42], which combines convolutional layers for spatial patterns with recurrent units for temporal dependencies. We evaluated several ML model architectures, namely ConvLSTM, Conv1D, Conv2D, Conv1D–LSTM, and Conv2D–LSTM, on an 80/10/10 training, validation, and test split (Supplementary Table 6). We evaluate eight configurations per architecture with early stopping and a 300-epoch maximum, selecting each architecture’s configuration by minimum validation loss. ConvLSTM achieved the best test performance ($R^2$ = 0.87, MAE = 0.07, RMSE = 0.15). It received within-WMA pixel arrays, whereas the four alternatives received WMA-average time series, so the comparison reflects both architecture and input representation.

Each training sample consists of a 12-month sequence of temperature and precipitation with five static socioeconomic and water-use predictors. Pixels from one WMA are padded and reshaped into $27 \times 27$ arrays. The target is one WBM-simulated unmet demand for that WMA in the following month. The network (Supplementary Table 4) includes one ConvLSTM2D layer with 32 filters and a $5 \times 5$ kernel, batch normalization, two dense layers with 64 and 32 units, dropout of 0.1, and a sigmoid output that constrains predictions to [0, 1]. We train with Adam at an initial learning rate of $10^{-4}$ and use Huber loss.

The 2010–2019 simulation contains 89,964 WMA–month targets across 833 WMAs, from January 2011 through December 2019. For emulator training, we use a fixed 90% training / 10% validation split. The validation loss was used for learning-rate reductions, early stopping, and checkpoint selection. We retrain the model with seeds 42, 1024, 1234, 2025, and 2048 to assess variation in explanations across similarly performing ML models. Weight initialization and batching of the data varied across fits, unlike the training/validation sample split. Extended Data Table 2 contains statistics on the training and validation metrics.

We assess temporal generalization with a year-blocked cross-validation design, holding out data from years 2011, 2013, 2015, 2017, and 2019 in turn. For each fold, we exclud target samples from the immediately adjacent years wherever available. This keeps the input and target months used for training and early stopping disjoint from those used for testing. Weather from an excluded year could still supply the required input history as this was not used to assess validation. The mean test $R^2$ across the five held-out years was 0.81 (emulator range 0.77-0.85) (Extended Data Table 2).

## Explainable Artificial Intelligence (XAI) Methods

To characterize explanation uncertainty, we compare five XAI methods that attribute input importance in different ways (see Extended Data Table 1 for more information):

1. Occlusion measures how an emulator's prediction changes when one input is replaced by a baseline's values[46]: for each WMA-month, the prediction with every input minus the mean prediction with that input taken from each of the 48 observed baselines (Supplementary Table 7).

2. Permutation Feature Importance (PFI) measures the change in model performance when input values are permuted across samples, thereby disrupting their association with the target while preserving their marginal distribution[39,47].

3. SHapley Additive exPlanations (SHAP) computes each input's average marginal contribution to predicting output values across all possible input coalitions[16]. We use exact, ungrouped SHAP to explain each data instance.

4. Local Interpretable Model-agnostic Explanations (LIME) fits sparse linear surrogates around individual predictions using perturbed samples drawn from a local neighborhood[45].

5. Expected Gradients (EG) attributes predictions by integrating input gradients along a path from a set baseline input to the observed input before averaging, providing a path-based estimate of each input's expected contribution to the prediction difference from baseline[48]. Integrated Gradients (IG) is a related measure which computes an average baseline for the gradient integration path[49]. We use IG for the domain-average baseline as a test showed minimal difference from EG computed over that baseline set.

We also use several other methods that have been used in the literature, but only use these as supplementary comparisons rather than as part of the main results, as they either do not give us spatially-distributed importances (Connection Weights[58]), they are not analogous to the other methods ((Vanilla) Gradients calculates local sensitivities, rather than contributions to the prediction relative to a baseline[59]), or they are relative to a fixed baseline and do not facilitate the baseline-switching comparison (Input x Gradient[60,61]).

Values are first computed for the full spatiotemporal input vector associated with each prediction in the explanation set, yielding an attribution value for each input, grid cell, and lagged month in the 12-month input sequence. Several of the inputs used for our analysis are static over the time horizon (Supplementary Table 3). This raises the potential that these inputs are used primarily as WMA identifiers by the ML models[62]. However, we interpret high levels of importance attributed to these inputs as still meaningful, as they suggest that unmet demand would be substantially different if the specific value associated with a WMA were substituted for a baseline value.

We summarize the explanations for a WMA using its importance profile, the share of summed absolute scores for a given input from a given XAI method over all 108 months from the 2011-2019 simulation period. Shares from all seven inputs in a profile sum to one and are reported as a percent. Using absolute values keeps an input's positive and negative scores in different months from cancelling. The profiles describe how each emulator's predictions of WBM's simulated unmet demand depend on its inputs; they are not estimates of the inputs' causal effects on simulated or actual unmet demand.

Finally, we recompute attributions using 1,000 bootstrap resamples of the explanation data, using a time-blocked bootstrap where full years are resampled to generate alternative nine-year sequences.

## XAI Baselines

Four of the methods we use (SHAP, LIME, occlusion, and EG) explain a prediction relative to a baseline, which are inputs against which the to-be-explained prediction’s inputs are compared. To assess the impact of baseline choice, we compare two different baseline sets. The observed baseline set consists of 48 samples of WMA-months drawn at random as four blocks of 12. Each block corresponds to a calendar month, with all four samples coming from different calendar years. No WMA can be repeated, so the baseline set captures the seasonal cycle with samples from 48 distinct WMAs.

The domain-averaged baseline set consists of 24 domain-averaged values, two for each calendar month to also capture the seasonal cycle. In this case, for each sample a year is drawn and the input windows for all WMAs are averaged together for that month, weighted by WMA area. Unlike the observed baseline samples, these are not “real” WMA-month samples.

We intentionally do not include per-WMA baselines to allow us to characterize differences across WMAs which might contribute to unmet demand; using a baseline with samples within each WMA would control for the conditions within that WMA. This is analogous to the “true to the model” or “true to the data” question characterizing many XAI choices[63]. As a result, while they involve comparisons that require extrapolation[64], this is what can create XAI disagreement across equally-skilled emulators.

## Importance Shift

Our metric for disagreement, the importance shift, is ½ of the L1 distance metric over the attribution vectors. The disagreement metric for two profiles P and Q is

$$d(P, Q) = \frac{1}{2} \sum_{i \in S}^{n} |P_i - Q_i|,$$

where *S* is the set of all inputs. As illustrated in Fig. 2, this measures the total importance shares that would have to be shifted from some inputs in *P* to those in *Q* to make them equal. Halving the measure avoids double-counting this distance, as both *P* and *Q* must sum to one and the raw sum would count both inputs where $P_i > Q_i$ and where $Q_i > P_i$.

The cross-seed disagreement over the set of emulators for a given WMA *w* and XAI method (plus a choice of baseline) is the importance shift averaged across the ten pairs of emulators:\

$$D_w = \frac{1}{10} \sum_{k \neq l} d(P_w^k, P_w^l),$$

where *k* and *l* are different emulators and $P_w^k$ is the profile from emulator *k*.

All emulators share the same architecture and hyperparameters and are subject to the same training procedure (including the same training and early-stopping datasets). Accordingly, we treat them as independent draws from this distribution of trained emulators (which is smaller than the full set of trained emulators, or even the Rashomon set[40] of emulators with similar levels of predictive skill). Under that assumption, $D_w$ is a U-statistic of order 2[65]. It is therefore an unbiased estimate of the expected importance shift. Our estimates of $D_w$ and its average across all WMAs are provided with leave-one-emulator-out jackknife standard errors unless otherwise mentioned.

## Importance Shift Decomposition

We measure the effect of individual choices (training with a different seed, XAI method, baseline set, and evaluation-year sample) on attribution disagreement by calculating the importance shift and the top-driver (for each WMA) change rates when comparing the two treatments across all other combinations of methods and/or models. The mean shift in disagreement or driver-change frequency for a given change is shown in Figure 5 and Extended Data Fig. 3, which also shows the specific shifts for paired models and/or methods. Interactions between training seed and method and/or baseline set shown in Extended Data Fig. 3 are calculated using a double-difference calculation. First, we calculate the shift in the method and/or baseline when holding each emulator (associated with a particular seed) constant. After computing these attribution differences, we then calculate the difference between both changes to estimate the sensitivity of the importance shift to the specific emulator.

## Comparison of Main Effects and Interactions

We report both SHAP interactions and pairwise removal interactions. Pairwise removal interactions are the sum of two inputs’ individual occlusion scores minus the occlusion score from both inputs removed simultaneously. For both methods, we split each emulator’s signed SHAP and occlusion scores into main effect and interaction parts. For each emulator, WMA-month, and input, let $\tau$ be the deviation of that input’s profile share for that emulator from the mean share, and let $\mu$ be the same deviation for the main effect (relative to the mean main effect). The main effects’ share of cross-seed disagreement is then $\frac{\sum \tau\mu}{\sum \tau^2}$ with the sum over all WMA-months and emulators. The sum of the main effect and interaction shares must sum to 100%, but either can exceed 100% or be negative when the two summed deviations oppose each other’s directions.

## Ensemble Averaging

SHAP, LIME, EG, and occlusion scores are linear in the emulator and can be averaged to aggregate explanations, with an equivalent disagreement computed between ensemble-averaged profiles. If the importance shift was a linear function and profiles distributed according to a Gaussian distribution, the cross-ensemble disagreement between disjoint ensembles of size $k$ would be the cross-seed disagreement scaled by $1/\sqrt{k}$ due to the reduction in variance with increased sample size. However, the importance shift is not linear. To project the impact of averaging, we keep the Gaussian assumption (which need not hold in practice) and construct a Gaussian distribution using the covariance and mean of the score arrays across emulators. We then simulate 200 replicates of ensemble sizes up to 64 from this distribution and estimate the resulting cross-seed disagreement (Extended Data Fig. 8c). This model replicates the disagreement for disjoint emulator sets (including unequal counts) from our emulators (Extended Data Fig. 8b). Our set can only support disjoint equal-sized ensembles of size 2, and other ensemble sizes are extrapolations using this Gaussian model.

## Acknowledgments

We would like to acknowledge high-performance computing support from the Derecho ([doi:10.5065/qx9a-pg09](https://doi.org/10.5065/qx9a-pg09)) and Casper systems (https://ncar.pub/casper) provided by the National

Center for Atmospheric Research (NCAR), sponsored by the National Science Foundation (NSF). This research was conducted with support from the Cornell University Center for Advanced Computing, which receives funding from Cornell University, the National Science Foundation, and members of its Partner Program. This work was supported by the U.S. Department of Energy, Office of Science, Biological and Environmental Research Program, Earth and Environmental Systems Modeling, MultiSector Dynamics under Cooperative Agreement DE-SC0022141. Any opinions, findings, conclusions, or recommendations expressed in this material are those of the authors and do not necessarily reflect the views of the funding agencies.

## Software Availability

The model code used in this study is available at https://github.com/srikrishnan-lab/xai-water-scarcity-paper/ under an MIT license. WBM is available from https://github.com/wsag/WBM.

## Data Availability

The input and output datasets are provided from links in the README at https://github.com/srikrishnan-lab/xai-water-scarcity-paper/.

## AI Statement

A large language model (Claude) was used to assist with code development, repository management, and figure design.

## Author Contributions

- Yifan Luo: Conceptualization, methodology, software, data analysis and visualization, writing – original draft, review & editing
- Danielle S. Grogan, Shan Zuidema, Richard B. Lammers: Conceptualization, methodology, software, supervision, writing – review & editing
- Jiameng Zheng, Matthew D. Lisk: Support on methodology, data analysis
- Karen Fisher-Vanden, Sheila M. Olmstead: Conceptualization, funding acquisition, project administration, supervision, writing – review & editing
- Vivek Srikrishnan: Conceptualization, methodology, funding acquisition, project administration, supervision, writing – original draft, review & editing

# Extended Data

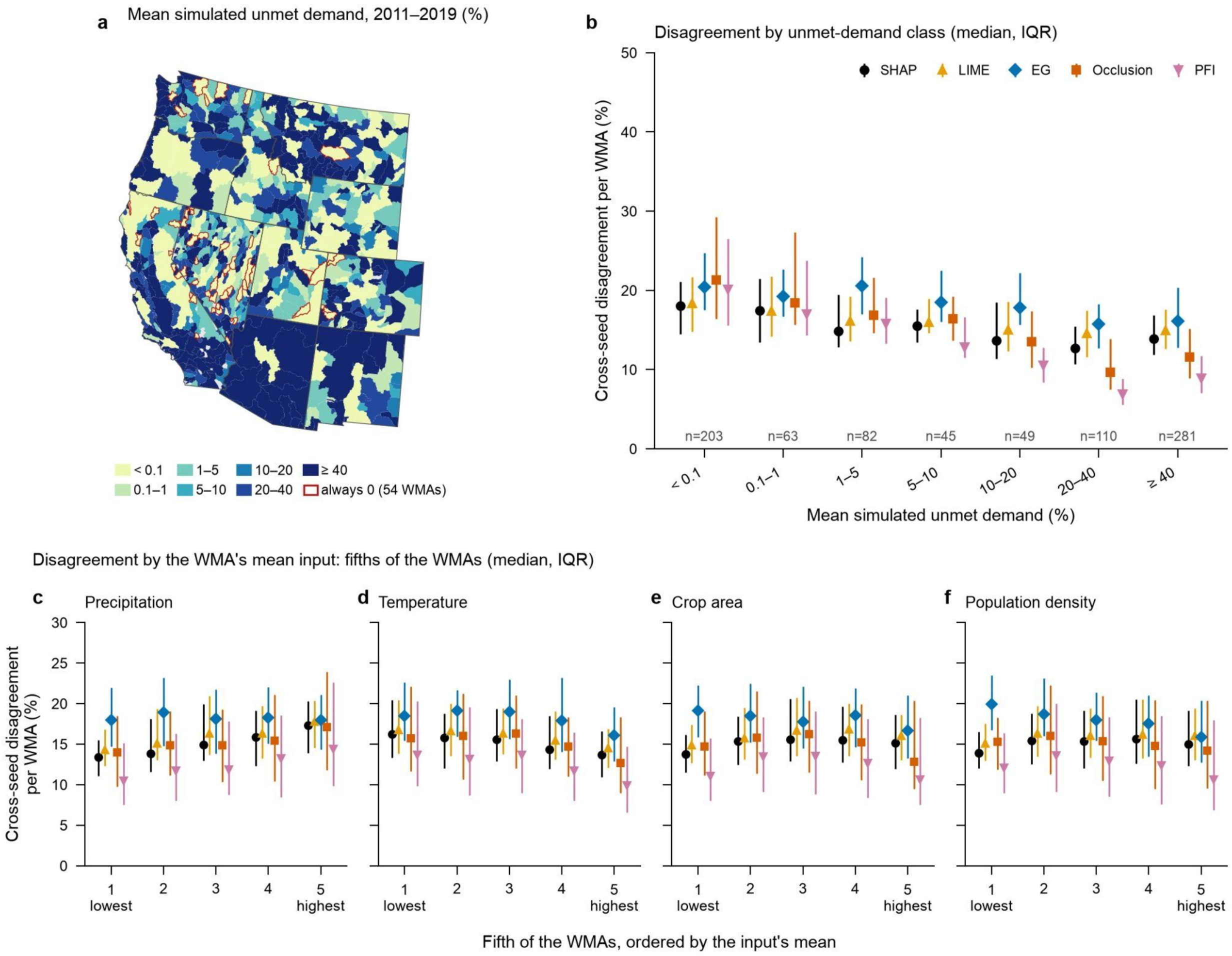

**Extended Data Figure 1**. Simulated unmet demand across the domain and cross-seed disagreement by unmet demand and input classes. (a) Map of our study domain, with WMAs colored by mean simulated unmet demand over the 2011–2019 study period. (b) Cross-seed disagreement by method and mean unmet demand (per WMA). (c-f) Cross-seed disagreement by method and fifths of the WMAs, ordered by the WMA's mean input, highlighting (c) precipitation, (d) temperature, (e) crop area fraction, and (f) population density.

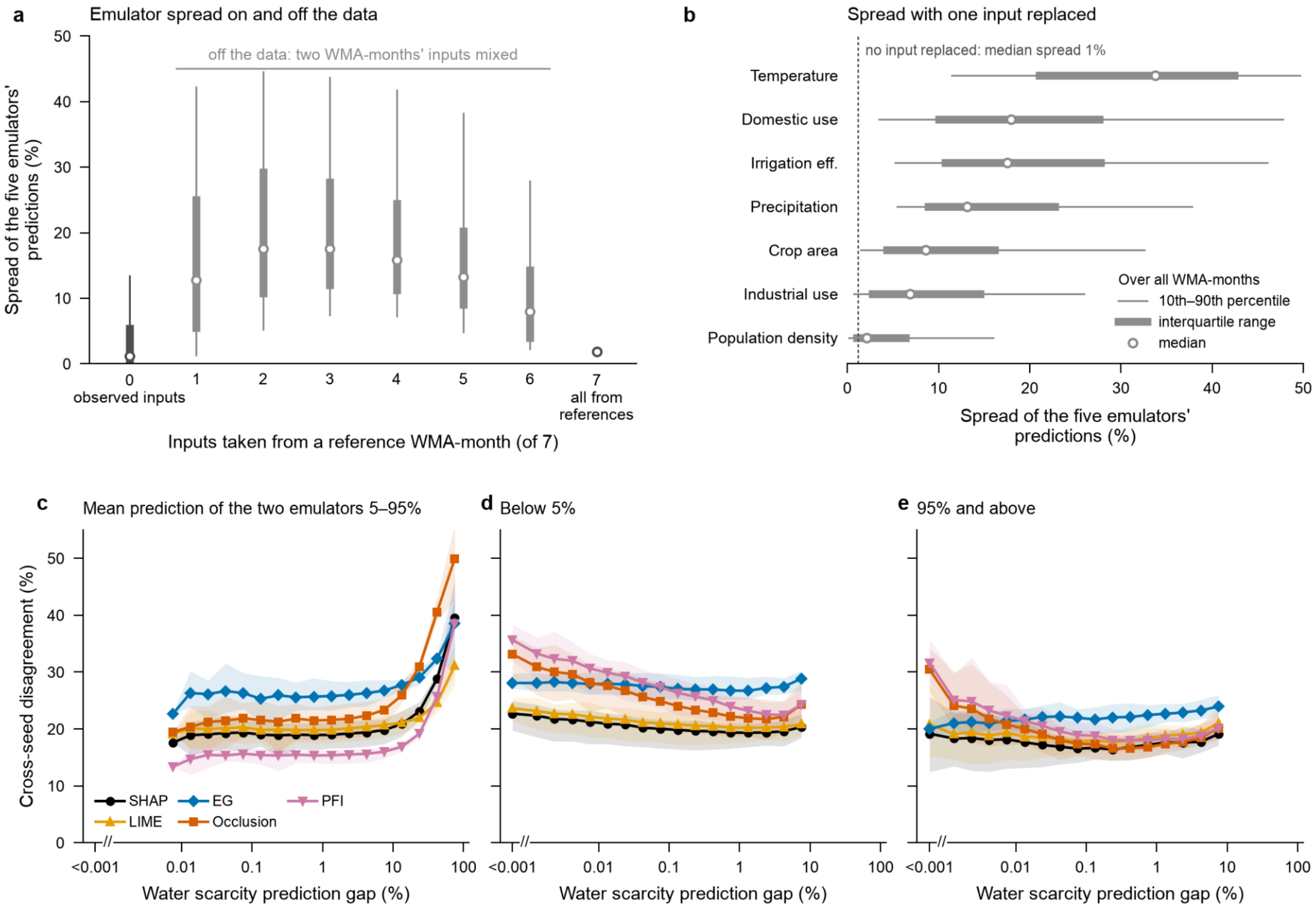

**Extended Data Figure 2**. Emulator prediction spread on and off input data and relationship between predictive similarity and cross-seed disagreement. (a) Comparison of emulator prediction spread for observed inputs, versus spread when an increasing number of inputs are substituted by values from observed baselines. (b) Emulator prediction spreads when each observed WMA-month input is replaced by a baseline value. The median spread across emulators for all pooled observed WMA-month inputs is 1% and is shown as the dotted line. (c-e) Cross-seed disagreement vs. unmet demand prediction gap per WMA-month by method broken out by unmet demand range: (c) 5-95%; (d) below 5%; and (e) 95% and above. The lines show the mean importance shift for each method between emulators with the given prediction gap; the shaded regions are between the minimum and maximum disagreements over all emulator comparisons.

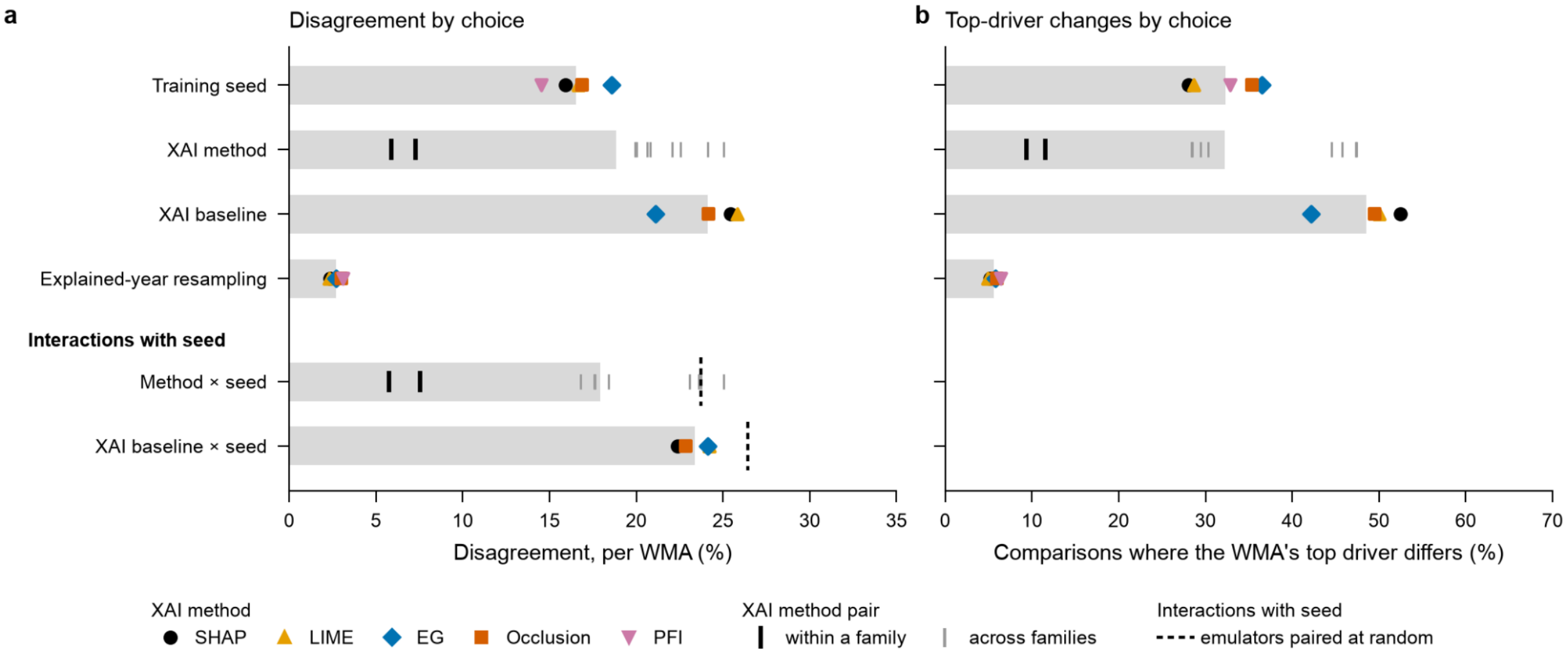

**Extended Data Figure 3.** Full-detail comparison of cross-seed attribution shifts by XAI modeling choice, expanding on Fig. 5, for (a) importance shift and (b) top-driver change rate. The gray bars give (a) the mean over XAI methods of disagreement per WMA and (b) the share of comparisons in which the WMA’s top driver changes when one choice changes: the emulator’s training seed, the XAI method, the XAI baseline, or the explained-year resampling. Markers show each method; ticks show each method pair (black within a family, gray across families). For the XAI method we also show the shift between switching within the same XAI method family and between different families. See Methods for details on how the interactions are computed.

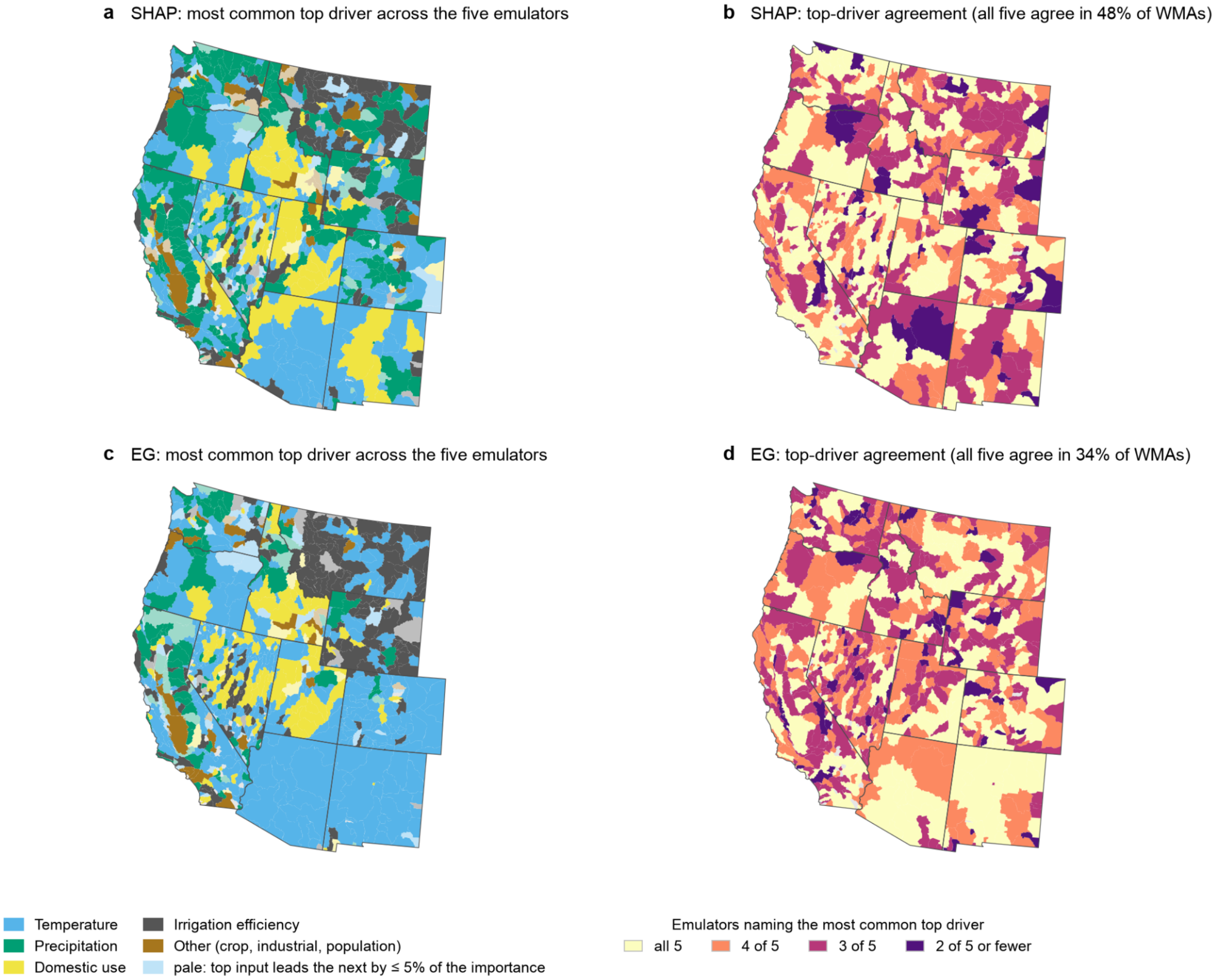

**Extended Data Figure 4.** Top-driver comparison maps. (a) The most common top driver of unmet demand for each WMA from SHAP across the five emulators; pale colors reflect a near-tie between two inputs, as defined by a mean attributed importance difference no greater than 5%. (b) Number of emulators naming the most common top driver from SHAP. (c, d) The same as a, b, but for EG.

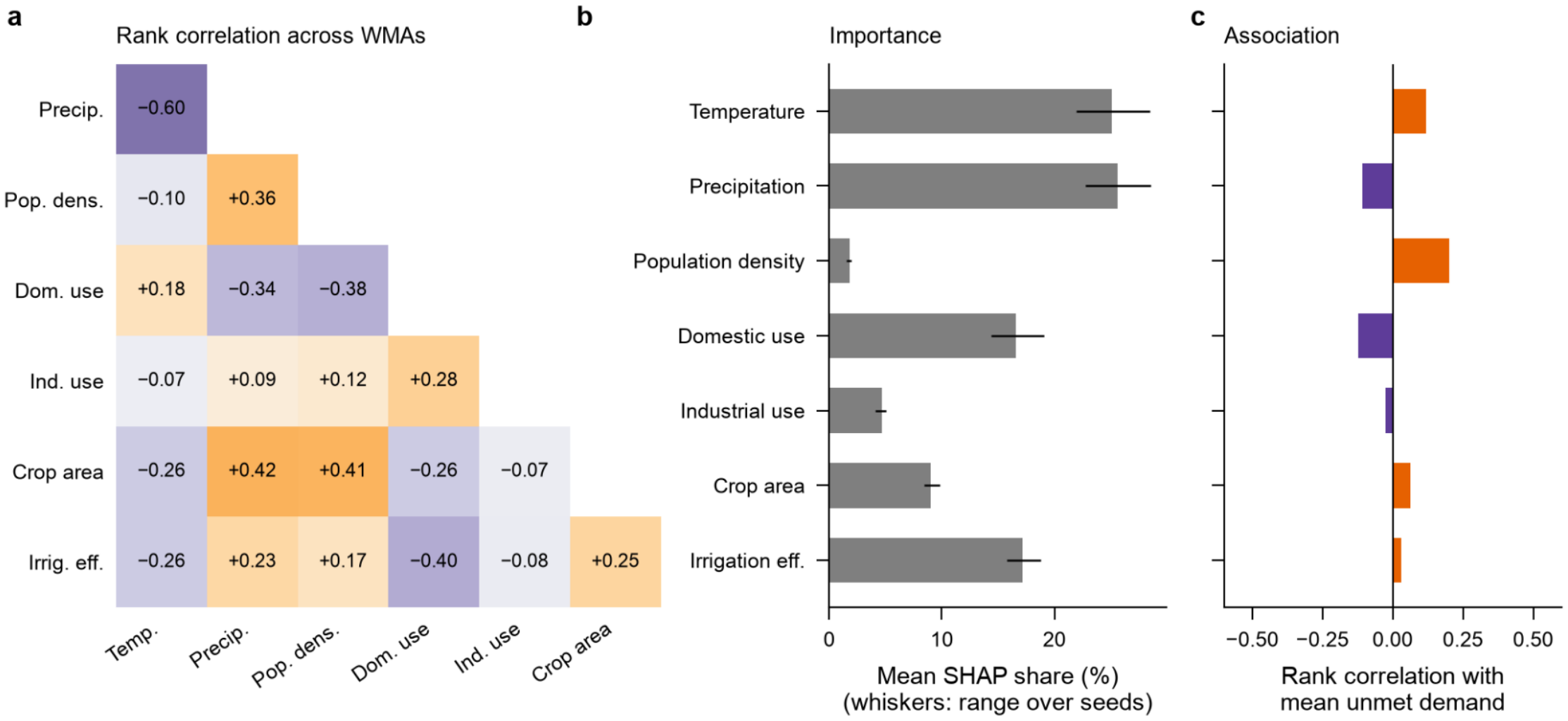

**Extended Data Figure 5.** Correlation between inputs and simulated unmet demand and comparison with SHAP-attributed importance. (a) Spearman (rank) correlation between inputs. Orange reflects positive correlations and purple negative correlations. (b) Mean SHAP attribution share for each input, averaged over all WMAs and emulators, with the whiskers marking ranges over all emulators. (c) Spearman correlation between inputs and mean unmet demand.

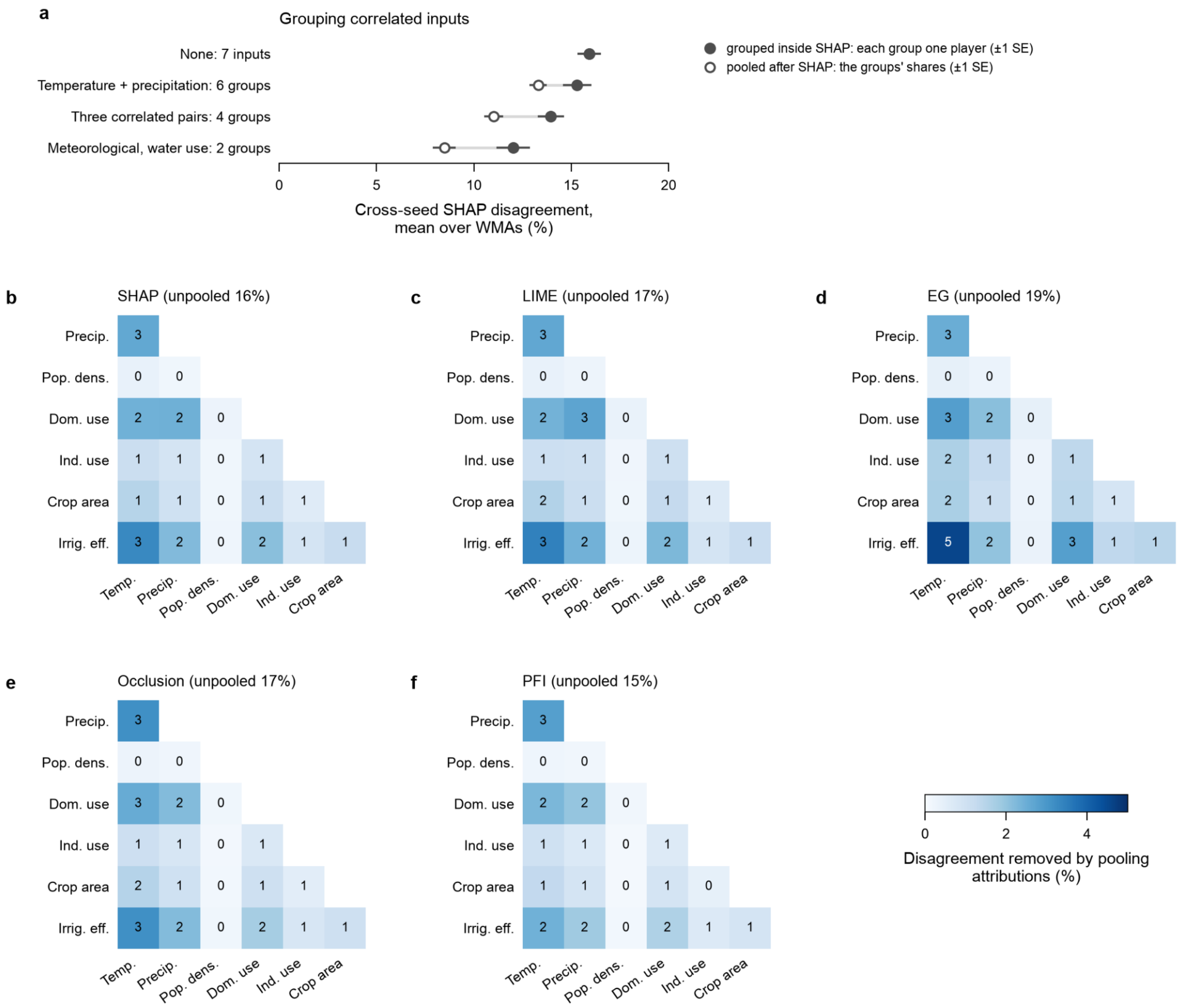

**Extended Data Figure 6.** Cross-seed disagreement removed by grouping inputs and pooling attributions from paired inputs by method. (a) Impact of grouping correlated inputs on cross-seed SHAP disagreement. The “three correlated pairs” are temperature and precipitation ($\rho=-0.60$), population density and crop area fraction ($\rho=0.41$), and domestic use and irrigation efficiency ($\rho=-0.40$). The filled marker shows the disagreement when the grouping occurs prior to computing SHAP attributions, the open marker when attributions are computed individually and then pooled together. (b-f) Cross-seed disagreement removed by pooling attributions from pairs of inputs by method. The unpooled cross-seed disagreement is given in the header for each method.

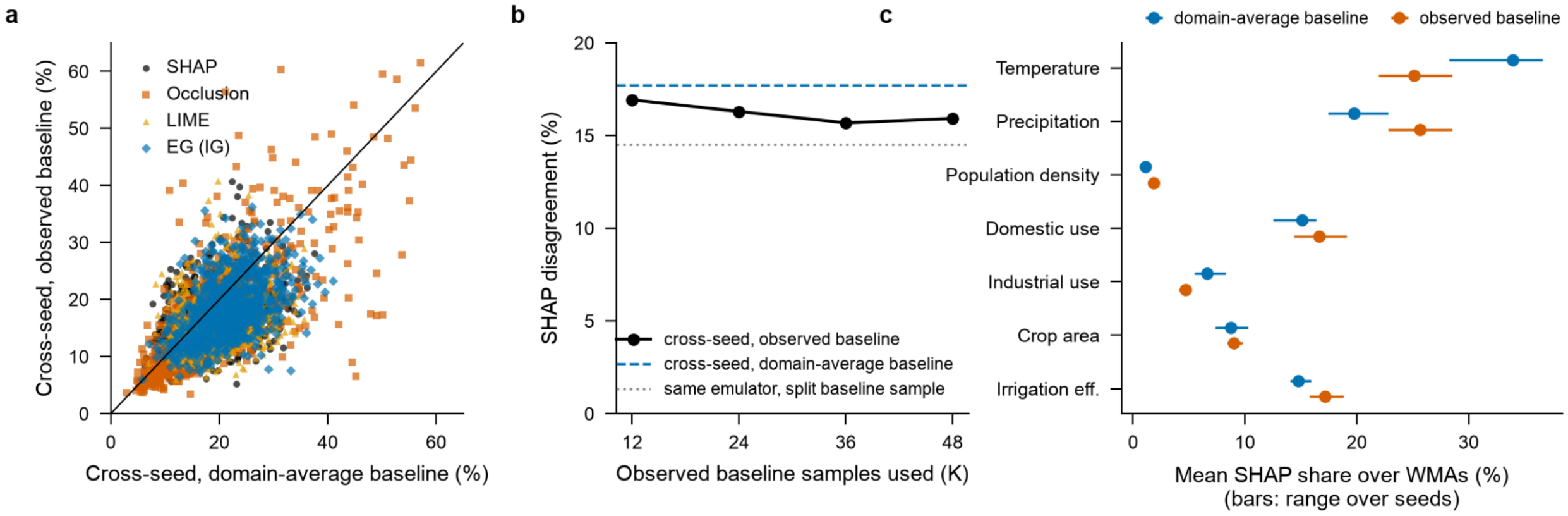

**Extended Data Figure 7.** Comparison of observed and domain-average baselines (see Methods). (a) Cross-seed disagreement per WMA by method when using the observed vs. domain-average baseline. (b) SHAP disagreement as a function of the number of observed baseline samples, compared to the domain-average level (blue dashed line); the black dotted line shows the importance shift from the same emulator computed using different halves of the baseline samples (24 samples each). (c) Comparison of the mean SHAP importance profile over all WMAs by input for the observed vs. domain-average baseline.

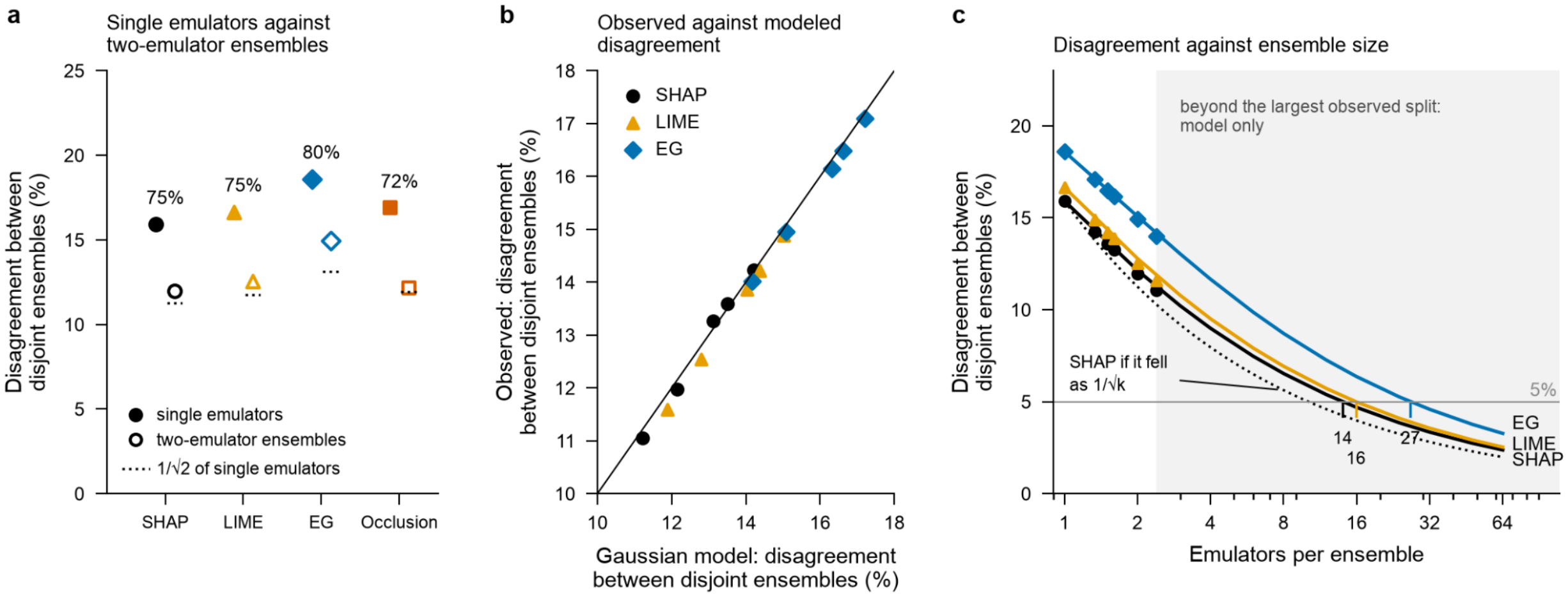

**Extended Data Figure 8**. Potential for reduction in cross-seed importance disagreement through ensemble averaging. (a) Reduction in disagreement by method (SHAP, LIME, EG, and Occlusion) for comparisons of a single emulator (filled) versus two-emulator averages (open). The dotted line is what would be expected if the shifts were reduced as independent and identically distributed noise, in this case $1/\sqrt{2}$. (b) Reduction in ensemble-averaged cross-seed disagreement with different splits of our five emulators, including comparisons of one-, two-, three-, and four-emulator ensembles, compared with the modeled cross-seed disagreement from a Gaussian model of importance shift based on the covariance of our five emulators. (c) Extrapolation using the Gaussian model of the decrease in cross-seed disagreement as a function of ensemble size for SHAP, LIME, EG. The markers are the shifts from emulator ensemble splits, and the lines are the disagreements projected by the Gaussian model. The black dotted line is a comparison for the expected reduction if cross-seed disagreements were reduced by $1/\sqrt{k}$, where k is the ensemble size. The numbers are the estimated ensemble size required to reduce cross-seed disagreement below 5%.

| Method | Family | Full Name | What it measures |
| --- | --- | --- | --- |
| **SHAP** | Coalition-based | SHapley Additive exPlanations | Shapley value contributions of each input to individual predictions |
| **LIME** | Coalition-based | Local Interpretable Model-agnostic Explanations | Local linear surrogate fit around each instance |
| **Occlusion** | Removal-based | Occlusion | Change in prediction when an input is replaced by the baselines' values |
| **PFI** | Removal-based | Permutation Feature Importance | Decrease in performance when an input is permuted (breaks association) |
| **EG** | Gradient-based | Expected Gradients | Mean of the integrated-gradients contributions over the baselines, i.e., contribution to $\hat{y}(x) - E[\hat{y}(x')]$ |
| **IG** | Gradient-based | Integrated Gradients | Accumulated input contribution along the interpolation path from baseline to input, i.e., contribution to $\hat{y}(x) - \hat{y}(x')$ |
| **Input × Gradient** | Gradient-based | Input × Gradient Attribution | Input magnitude weighted by local prediction sensitivity ($x \cdot \partial\hat{y}/\partial x$) |
| **Gradient** | Gradient-based | Input Gradient (Vanilla Gradients) | Sensitivity of predictions to small changes in input ($\partial\hat{y}/\partial x$) |
| **Weight** | Model weights | Connection Weights (Garson's Algorithm) | Magnitude of learned weights as proxy for input influence |

**Extended Data Table 1**: Overview of XAI methods used in this analysis. The first six (counting EG and IG separately) are used in the main results, and the last three are used in the supplementary methods as comparisons.

| Seed | Training $R^2$ | Early-stopping $R^2$ | Early-stopping MAE | Cross-Validation $R^2$ | Cross-Validation MAE | Cross-Validation RMSE |
| --- | --- | --- | --- | --- | --- | --- |
| **42** | 0.97 | 0.91 | 0.05 | 0.81 (0.77–0.85) | 0.07 (0.06–0.08) | 0.17 (0.15–0.19) |
| **1024** | 0.96 | 0.90 | 0.05 | 0.81 (0.76–0.85) | 0.07 (0.06–0.08) | 0.17 (0.15–0.20) |
| **1234** | 0.96 | 0.91 | 0.05 | 0.81 (0.77–0.85) | 0.07 (0.06–0.08) | 0.17 (0.15–0.20) |
| **2025** | 0.97 | 0.91 | 0.05 | 0.81 (0.77–0.85) | 0.07 (0.06–0.08) | 0.17 (0.15–0.20) |
| **2048** | 0.97 | 0.91 | 0.05 | 0.81 (0.77–0.86) | 0.07 (0.06–0.08) | 0.17 (0.15–0.20) |

**Extended Data Table 2**: Emulator training, validation, and cross-validation skill. The training/validation split (90/10) was fixed across all emulators. The cross-validation design involves holding out entire years (and the prior input year required for ConvLSTM prediction) and is described in the Methods. The cross-validation metrics are the mean over the five held-out year folds with the range over all individual emulators provided in parentheses.

# Supplementary Figures

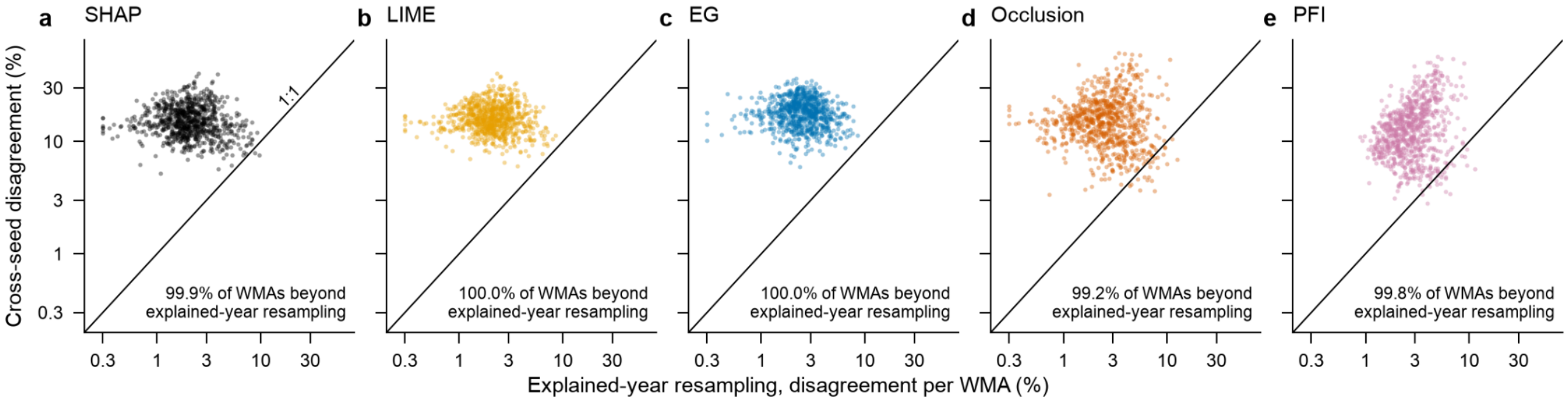

**Supplementary Figure 1**. Comparison of cross-seed disagreement and disagreement from explained-year resampling per WMA by XAI method. The diagonal line is a 1:1 line. (a) SHAP, (b) LIME, (c) EG, (d) Occlusion, (e) PFI.

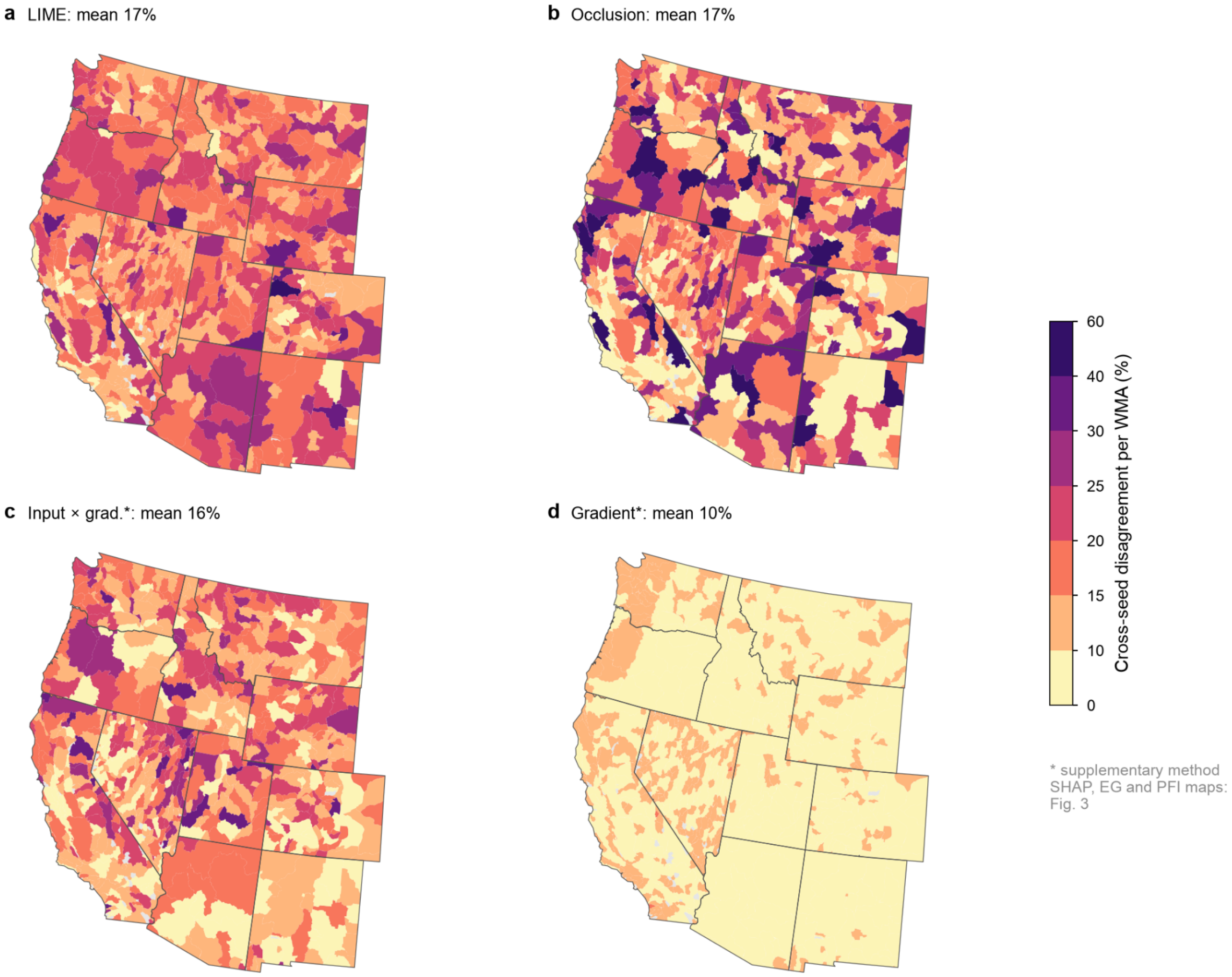

**Supplementary Figure 2**. Cross-seed disagreement by WMA for methods not shown in Fig. 3: (a) LIME, (b) Occlusion, (c) Input × gradient, (d) Gradient. Asterisks for the gradient methods reflect that they are not included in the main analysis for reasons given in the Methods.

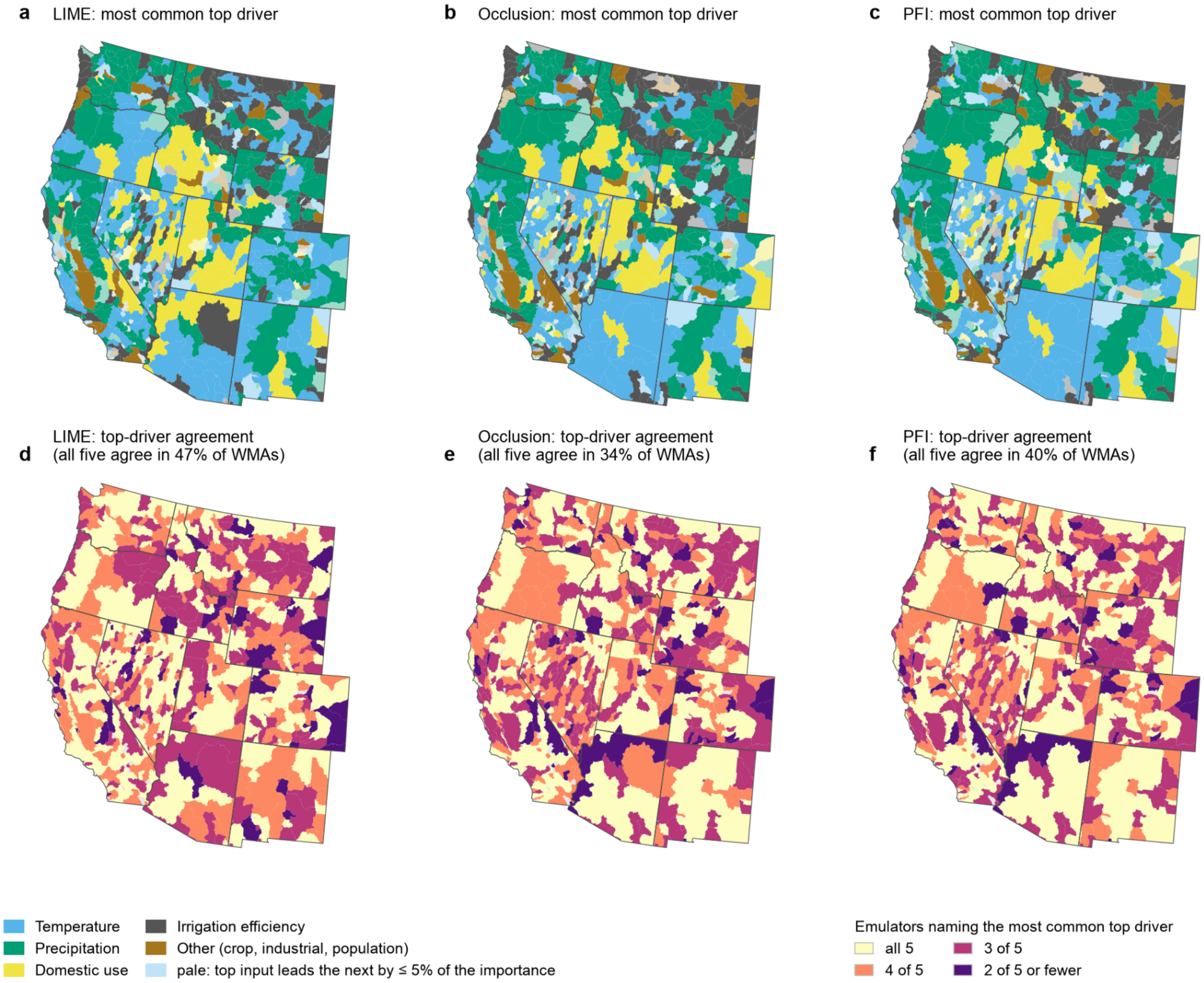

**Supplementary Figure 3:** Most common top drivers across emulators (a-c) and the number of emulators which agree on the top driver (d-f), as in Extended Data Fig. 4 for the other main methods: LIME (a, d), Occlusion (b, e), PFI (c, f). For (a-c), pale blue means that average importance attributed to the top driver is no more than 5% more than that of the second top driver.

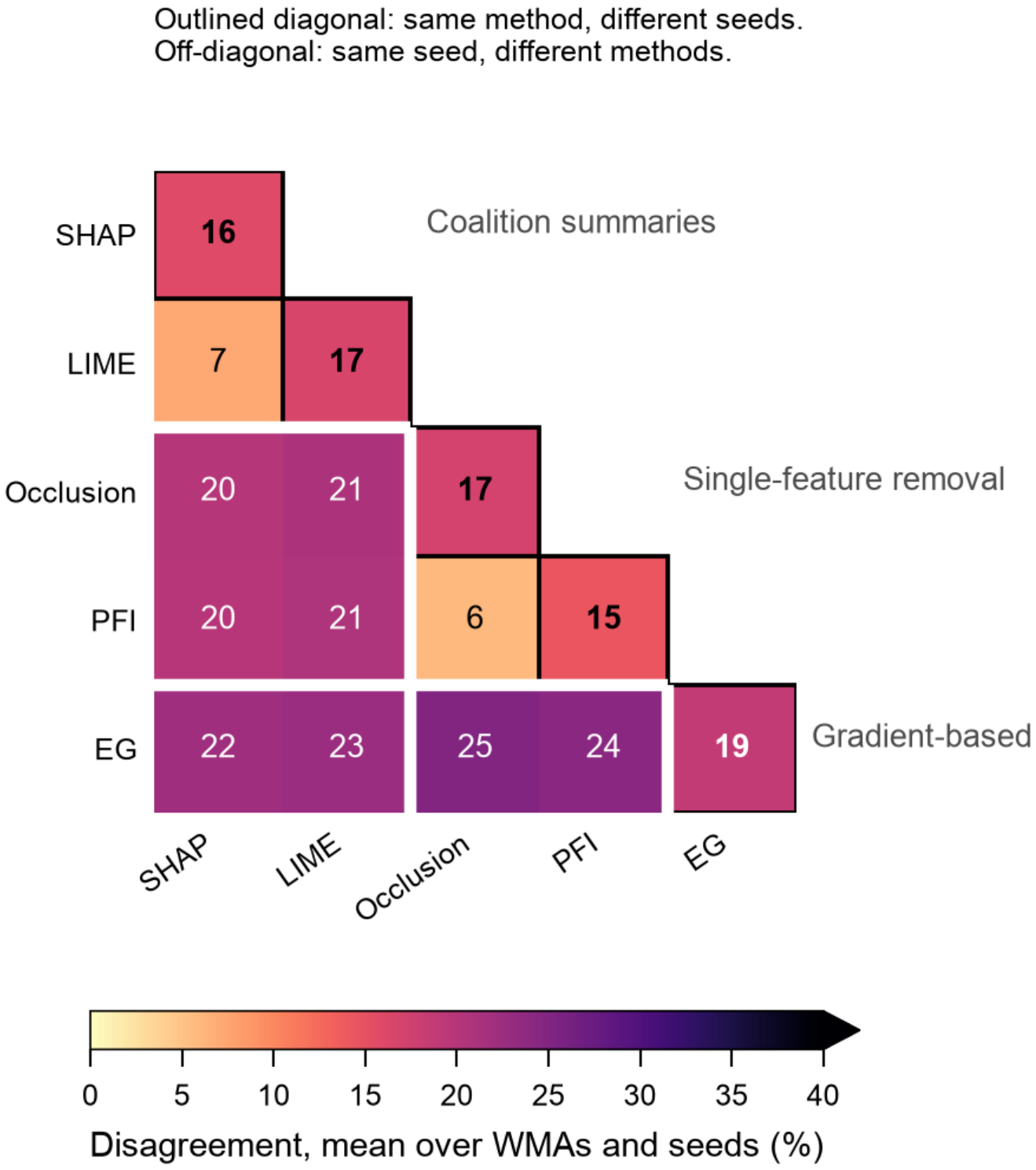

**Supplementary Figure 4**. Cross-seed disagreement, averaged over WMAs, across XAI methods, grouped by XAI method family. The main diagonal shows the cross-seed disagreement for the same method, the off-diagonal shows the mean disagreement when methods are switched for the same emulator. The alternative supplementary methods are shown as well in Supplementary Figure 6.

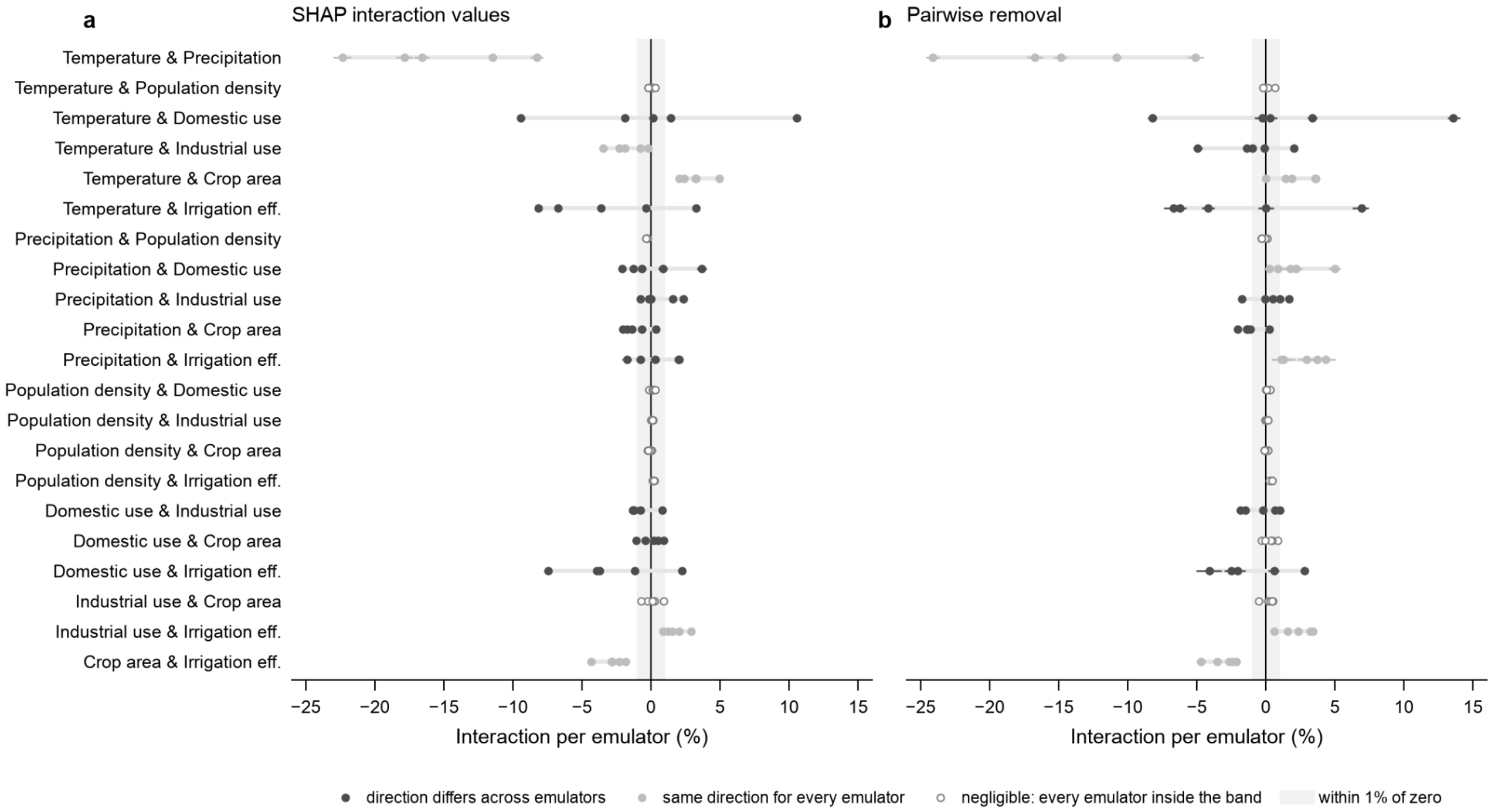

**Supplementary Figure 5**. All attributed signed interactions for (a) SHAP and (b) pairwise removal, expanding on Fig. 6b. The interactions for each emulator are shown as individual dots, in gray when the signs of all attributed effects across emulators share the same sign and in black when signs differ across emulators; open circles mean negligible interactions (every emulator within 1%, the gray band).

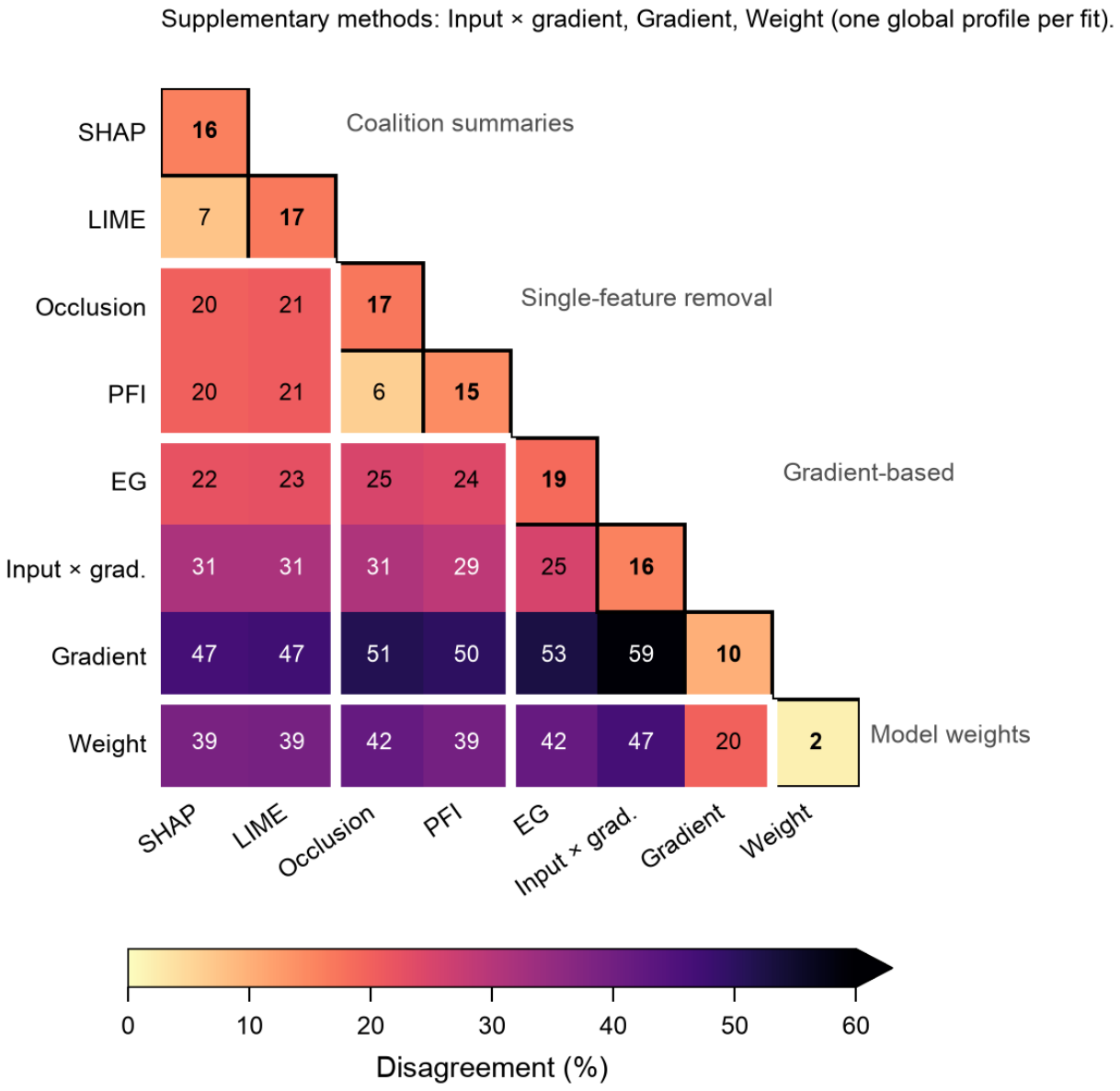

**Supplementary Figure 6**. As in Supplementary Figure 4, but including the non-main methods: input × gradient, gradient, and connection weights.

| Choice | Disagreement per WMA (%) | Difference from retraining (%) | With the emulators paired at random (%) |
| --- | --- | --- | --- |
| **Retrain (new seed)** | 17 ± 1 | — | — |
| **Switch the XAI method (any pair)** | 19 ± < 1 | +2 ± 1 | — |
| **Switch to a same-family XAI method** | 7 ± < 1 | −10 ± 1 | — |
| **Switch to a different-family XAI method** | 22 ± < 1 | +5 ± 1 | — |
| **Switch the XAI baseline** | 24 ± 1 | +8 ± 1 | — |
| **Resample the explained years (same emulator)** | 3 ± < 1 | −14 ± 1 | — |
| **Method × seed** | 18 ± 1 | — | 24 |
| **XAI baseline × seed** | 23 ± 1 | — | 26 |

**Supplementary Table 1**. Comparison of importance shifts (with +/-1 leave-one-seed-out jackknife standard errors) and the differences from retraining the emulator with a different seed, as visualized in Fig. 5 and Extended Data Fig. 3. Standard errors that would round to zero are presented as <1%. Also included are interactions (see Methods) and values if the changes in methods and baseline were assessed on randomly paired emulators.

| **Input** | **SHAP: main effect share (%)** | **Occlusion: main effect share (%)** |
| --- | --- | --- |
| **Temperature** | 103 | -4 |
| **Precipitation** | 69 | 3 |
| **Population density** | -6 | 0 |
| **Domestic use** | 51 | 1 |
| **Industrial use** | 70 | 2 |
| **Crop area** | 36 | 1 |
| **Irrigation efficiency** | 78 | 6 |
| **All inputs** | 77 | 1 |

**Supplementary Table 2**. Main effect importance share for each input and the cumulative importance from main effects (versus interactions) for SHAP and occlusion. Each input's main-effect share is the covariance, across emulators, of its main-effect part with its total attribution, divided by the total attribution's variance, over all WMA-months. Main-effect and interaction shares sum to 100%, and fall outside 0–100% where the two parts offset each other.

| Input Variable | Source | Units | Native spatial resolution | Native temporal resolution |
| --- | --- | --- | --- | --- |
| **Precipitation** | ERA5 | m/hr | 0.1° × 0.1° | Daily → Monthly mean |
| **2-m Air Temperature** | ERA5 | Kelvin | 0.1° × 0.1° | Daily → Monthly mean |
| **Population density** | UNWPP GPW v4 (2015) | $people/km^2$ | 0.04167° × 0.04167° | Static |
| **Domestic/Industrial use per capita** | USGS NWIS (2016) | $m^3$/person/year | 0.0833° × 0.0833° | Static |
| **Crop area fraction** | LUH2 / USDA CDL (2000) | % area | 0.0833° × 0.0833° | Static |
| **Irrigation efficiency** | WBM-calibrated to USGS (2010) | fraction (0–1) | 0.0833° × 0.0833° | Static |

**Supplementary Table 3**. Input datasets used by WBM and as inputs for the emulators in this analysis, along with their units and spatial and temporal resolutions over the simulation period.

| Layer | Output shape | Parameters | Settings |
| --- | --- | --- | --- |
| **Input** | 12 × 27 × 27 × 7 | 0 | 12 months × 27 × 27 grid cells × 7 inputs |
| **ConvLSTM2D** | 27 × 27 × 32 | 124,928 | 32 filters, 5 × 5 kernel, same padding, ReLU activation, recurrent dropout 0.1 |
| **Batch normalization** | 27 × 27 × 32 | 128 | 64 trained (scale and shift), 64 running means and variances |
| **Flatten** | 23,328 | 0 | |
| **Dense 1** | 64 | 1,493,056 | 64 units, ReLU activation |
| **Dropout** | 64 | 0 | rate 0.1 |
| **Dense 2** | 32 | 2,080 | 32 units, ReLU activation |
| **Dropout** | 32 | 0 | rate 0.1 |
| **Output** | 1 | 33 | 1 unit, sigmoid activation |
| **Total** | | 1,620,225 | |

**Supplementary Table 4.** ConvLSTM2D emulator model architecture used for all of the emulators in this study.

| Setting | Value |
| --- | --- |
| **Training seeds** | 42, 1024, 1234, 2025, 2048 |
| **Split** | Random, the same for every seed: 80,967 training and 8,997 early-stopping WMA-months (90% and 10%) |
| **Early-stopping set** | Early stopping, learning-rate reduction and checkpoint selection |
| **Input scaling** | One scaler for all WMA-months, fitted before the split |
| **Optimizer** | Adam, learning rate 0.0001, $\varepsilon = 10^{-8}$, gradient norm clipped at 1 |
| **Loss** | Huber ($\delta = 1$, the Keras default) |
| **Batch size** | 8 |
| **Epochs** | At most 1,000; early stopping from epoch 50, after 20 epochs without an improvement of 0.0001 |
| **Learning-rate reduction** | × 0.7 after 12 epochs without an improvement of 0.0001, down to $10^{-7}$ |
| **Regularization** | Dropout 0.1 after each hidden dense layer, recurrent dropout 0.1, batch normalization, gradient clipping; no weight penalty |
| **Checkpoint** | The epoch with the lowest early-stopping loss |
| **Epochs trained (best epoch)** | seed 42: 163 (157); seed 1024: 110 (110); seed 1234: 124 (120); seed 2025: 140 (140); seed 2048: 140 (135) |
| **Parameters** | 1,620,225 |

**Supplementary Table 5.** Training settings for the ConvLSTM2D emulators (Supplementary Table 4).

| Model Architecture | $R^2$ | MAE | RMSE | Huber Loss |
|---|---|---|---|---|
| **Conv1D** | 0.29 | 0.27 | 0.34 | 0.06 |
| **Conv2D** | 0.68 | 0.15 | 0.23 | 0.03 |
| **Conv1D+LSTM** | 0.51 | 0.20 | 0.28 | 0.04 |
| **Conv2D+LSTM** | 0.68 | 0.14 | 0.23 | 0.03 |
| **ConvLSTM2D** | 0.87 | 0.07 | 0.15 | 0.01 |

**Supplementary Table 6.** Comparison of the ConvLSTM2D emulator architecture used in this study vs. simpler emulator architectures on a held-out validation set.

| Method | Used in | Baselines | Computation |
|---|---|---|---|
| **SHAP** | Main analyses | 48 observed WMA-months: 4 blocks of 12, one per calendar month, drawn from the training set | Exact Shapley values over all 128 coalitions of the seven inputs; an input left out of a coalition takes the baseline's values; averaged over the baselines |
| **LIME** | Main analyses | The same 48 | LIME's weighted ridge regression (cosine distance, kernel width 0.25, ridge penalty 1) on all 128 coalitions, enumerated rather than sampled |
| **Occlusion** | Main analyses | The same 48 | The prediction with every input minus the prediction with the input taken from the baseline, averaged over the baselines |
| **PFI** | Main analyses | None (other WMA-months' values) | The input replaced by the same input of another WMA-month, by a random permutation of the WMA-months; 10 permutations, the same for every emulator; the mean absolute change in prediction |
| **EG** | Main analyses | The first 24 of the 48 | Integrated gradients from each baseline to the WMA-month, 128 Gauss–Legendre points per path, averaged over the baselines |
| **IG** | XAI baseline switch, as EG's counterpart | The mean of the 24 domain-average baselines | Integrated gradients along the straight path from that mean, 512 trapezoid intervals |
| **Input × Gradient** | Supplementary Fig. 6 | None | Input times gradient, summed over the input's 12 months and grid cells |
| **Gradient** | Supplementary Fig. 6 | None | Mean absolute gradient over the input's 12 months and grid cells |
| **Weight** | Supplementary Fig. 6 | None | Mean absolute input weight of the ConvLSTM2D layer for the input; one value per emulator, not per WMA-month |

**Supplementary Table 7**. Settings used for each XAI method in our analysis.